\documentclass{article}
\usepackage{arxiv}
\usepackage[T1]{fontenc}
\usepackage{amsmath, amssymb}
\DeclareMathOperator*{\argmin}{arg\,min}
\DeclareMathOperator{\BCE}{BCE}
\usepackage{graphicx}
\usepackage{float}
\usepackage{wrapfig}
\usepackage[section]{placeins}
\usepackage{booktabs}
\usepackage{microtype}
\usepackage[numbers,sort]{natbib}
\usepackage{tikz}
\usetikzlibrary{arrows.meta, positioning, fit, backgrounds, shapes.geometric, calc, patterns, bending}
\usepackage{xurl}
\usepackage[hidelinks]{hyperref}
\usepackage[capitalise]{cleveref}

\DeclareRobustCommand{\stepno}[1]{\tikz[baseline=(n.base)]\node[circle, fill=black, text=white,
  font=\scriptsize\bfseries, inner sep=0pt, minimum size=1.05em] (n) {#1};}

\title{SAT Solving with Neural Cellular Automata}
\author{
  Linus Eickhoff \\ EPFL \\ {\small linus.eickhoff@epfl.ch}
  \And
  Ehsan Pajouheshgar \\ EPFL \\ {\small ehsan.pajouheshgar@epfl.ch}
  \And
  Thomas Bourgeat \\ EPFL \\ {\small thomas.bourgeat@epfl.ch}
  \And
  Orr Paradise \\ Resolution \\ {\small papers@orrp.net}
}
\date{}

\makeatletter
\renewenvironment{table}{\@float{table}}{\end@float}
\makeatother
\usepackage{colortbl}
\definecolor{solverCAssata}{HTML}{2A78D6}
\definecolor{solverYalSAT}{HTML}{EDA100}
\definecolor{solverprobSAT}{HTML}{E87BA4}
\definecolor{solverPainless}{HTML}{EB6834}
\definecolor{solverMallobSat}{HTML}{1BAF7A}
\newcommand{\rowours}{\rowcolor{solverCAssata!18}}
\newcommand{\rowstripe}{\rowcolor{black!6}}
\newcommand{\pmse}[1]{{\scriptsize\,$\pm$\,#1}}

\begin{document}
\maketitle

\begin{figure}[!h]
  \centering
  \includegraphics[width=0.49\linewidth]{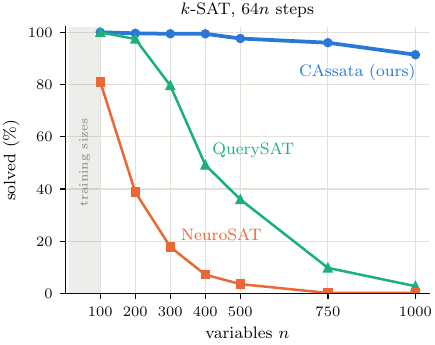}\hfill
  \includegraphics[width=0.49\linewidth]{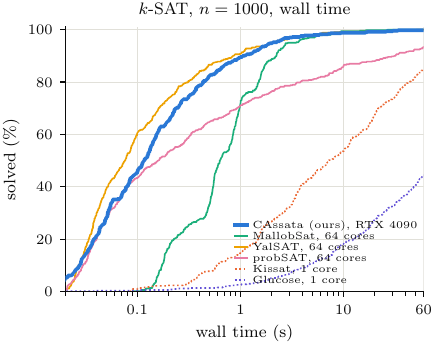}
  \caption{\textbf{CAssata, our neural cellular automaton for SAT.}
On satisfiable $k$-SAT with $n$ variables (i.e. NeuroSAT's SR distribution~\citep{selsam2019neurosat}),
we compare the fraction solved within $64n$ steps
(left, one run per solver per instance) and within a given time at $n=1{,}000$
(right, six parallel CAssata runs on an RTX 4090 versus CPU solvers on the indicated core counts).
Each size has 500 instances. See \cref{tab:sr1000-solvers,fig:scaling} for the hardware and repeated runs.}
  \label{fig:teaser}
\end{figure}

\begin{abstract}
Can a solver learn from failed searches on small Boolean satisfiability (SAT) instances
and find solutions on much larger ones?
We introduce \textbf{CAssata}, a neural cellular automaton that learns a
30K-parameter local rule for each problem family.
At each step, the same rule updates a random subset of literal occurrences in parallel.

CAssata generates its own training targets without externally supplied solutions.
A single failed search can supply many labeled training examples.
When a proposed assignment fails, \emph{hindsight planting} modifies the formula
so that the assignment satisfies it, while limiting changes to the original instance.
Given a solution to the original or modified formula, fixing any variable to its assigned
value leaves the remaining bits as a solution to the smaller formula.
\emph{Self-reduction sampling} draws one such labeled subproblem at random.

We test on random formulas and SAT encodings of combinatorial problems.
On random SAT, we train on up to 100 variables.
At 1{,}000 variables and 64{,}000 steps, CAssata averages 40.1\% solved on unfiltered
random 3-SAT near the threshold and 91.9\% on NeuroSAT's satisfiable $k$-SAT distribution.
The best neural baselines we tested solve 23.4\% on 3-SAT and 2.8\% on satisfiable $k$-SAT.
In a separate timed comparison on the same $k$-SAT instances, one rollout per instance on an RTX 4090
solves 498 of 500 within one minute each (median 0.17\,s), more than any classical solver
we tested on the same six-core workstation.
On Sudoku-Extreme~\citep{wang2025hrm}, CAssata trained on 1{,}000 easy puzzles
solves all 375{,}497 test puzzles remaining after unit propagation.
{}
On integer factorization, solve rates fall sharply even within the training range.

\end{abstract}

\section{Introduction}
\label{sec:introduction}
Few problems in computer science have been studied as extensively, in theory and in practice,
as Boolean satisfiability (SAT)~\citep{knuth2015satisfiability,biere2021handbook}.
In complexity theory, SAT is the canonical NP-complete problem~\citep{cook1971complexity,levin1973universal}.
Yet in practice, reducing a problem to SAT is often an effective way to solve it.
A satisfying assignment can encode a plan that reaches a goal~\citep{kautz1992planning}
or an input that exposes a bug in a program~\citep{clarke2004tool}.
We focus on the search problem of finding such an assignment.\footnote{Certifying \emph{un}satisfiability~\citep[Ch.~15]{biere2021handbook}
is an important problem in its own right, beyond the scope of this paper.}

Each application gives rise to a distribution over SAT instances.
The \emph{worst-case} hardness of SAT tells us little about the difficulty of a \emph{typical}
instance drawn from that distribution.
The distributions we study span a spectrum from random to structured SAT instances.
At one end, we draw clauses at random. At the other, we induce structure by encoding
instances of integer factorization and Sudoku as SAT formulas.
Our graph 3-coloring instances lie between randomness and structure.
For training, we start with random graphs from the $G(n,p)$ variant of the
Erd\H{o}s--R\'enyi model~\citep{erdos1959random}, but the SAT encoding imposes
the same coloring constraint on every edge (\cref{sec:setup-problems}).

Can we use samples from the distribution to learn a search heuristic that exploits such regularities?
Neural solvers let us learn such a heuristic while taking advantage of GPU parallelism \emph{within a single search step}.
NeuroSAT~\citep{selsam2019neurosat}, for example, updates all clause states in parallel,
then all literal states in parallel.

We may know how to sample \emph{instances} from the distribution of interest but not how to sample
\emph{solutions} alongside them.
Even when a solution is readily available, it need not be a good training target.
If a formula has many satisfying assignments, training a solver to reproduce one can penalize it for finding another.
Our supervised baseline for 3-coloring therefore favors solutions close to the solver's own prediction (\cref{sec:supervised}).

QuerySAT and ANYCSP learn without solution labels~\citep{ozolins2022querysat,tonshoff2023anycsp},
but in our experiments their solve rates decline as the number of variables grows (\cref{fig:scaling}).
Generalizing from small to large formulas is a form of \emph{length generalization} (cf.~\citep{anil2022length}).
A further difficulty is that larger formulas often require far more search steps than we unroll during training.

To address both challenges, we learn a single local update rule, shared across literal occurrences and across search steps.
We introduce \textbf{CAssata},\footnote{Cassata is a Sicilian dessert. In case you wonder, \textbf{C}ellular \textbf{A}utomata \textbf{s}olve \textbf{SAT}, \textbf{a}ctually.}
a neural cellular automaton (NCA)~\citep{mordvintsev2020growing} that applies this rule
in parallel to a random subset of literal occurrences at each step.
We call a sequence of such steps a \emph{rollout}.
For each family, we train a 30K-parameter rule on small, unlabeled formulas,
using CAssata's own search attempts to generate training targets.
On both random 3-SAT near the satisfiability threshold~\citep{crawford1996experimental}
and satisfiable $k$-SAT, NeuroSAT's SR($n$) family with clauses of varying length~\citep{selsam2019neurosat},
we train on at most 100 variables.
At 1{,}000 variables, CAssata solves more instances than any neural baseline we tested
with the same step budget (\cref{fig:scaling}).

\subsection*{Our contributions}
Learning to solve an entire family of formulas gives us a freedom we lack when solving a single instance:
we can change the formula to fit the assignment.
We develop a general method for turning a failed search into a solved instance and sampling labeled subproblems from it.
The latter procedure applies more broadly to self-reducible search problems and may be of independent interest.

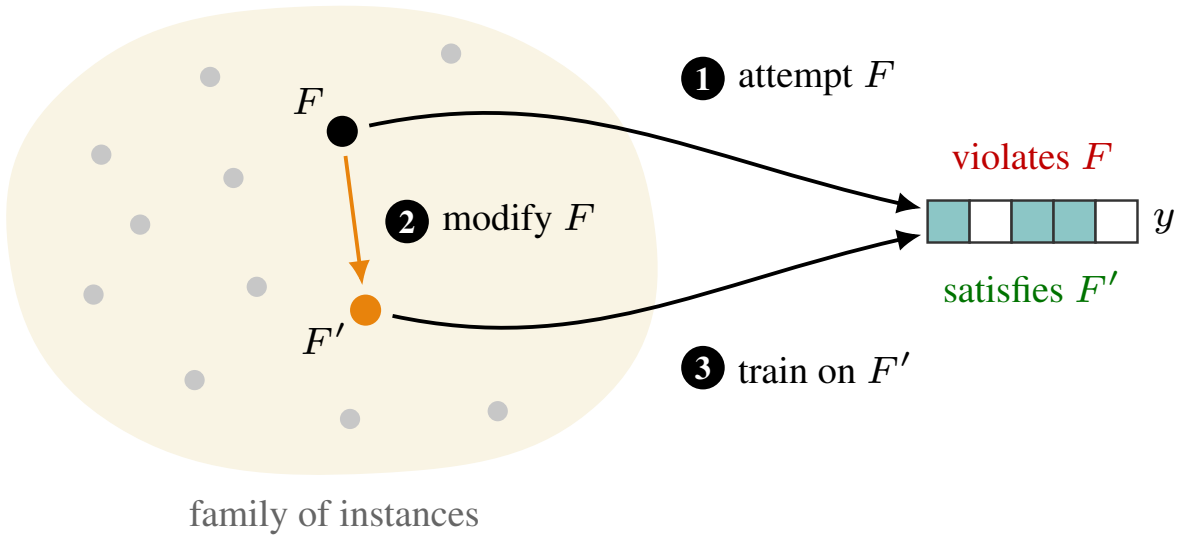
\begin{wrapfigure}{r}{0.48\linewidth}
  \centering
  \vspace{-0.6\baselineskip}
  \resizebox{\linewidth}{!}{\begin{tikzpicture}[
  font=\rmfamily\scriptsize,
  >={Latex[length=4.5pt,width=4pt]},
  flow/.style={->, line width=0.7pt},
  plant/.style={->, line width=0.7pt, draw=cnf},
  lbl/.style={font=\rmfamily\scriptsize, align=center, inner sep=1.5pt},
  note/.style={font=\rmfamily\scriptsize, text=black!60, align=center, inner sep=1.5pt},
  stepno/.style={circle, fill=black, text=white, font=\rmfamily\tiny\bfseries, inner sep=0pt, minimum size=0.28cm},
  inst/.style={circle, fill=black!22, inner sep=0pt, minimum size=0.13cm},
  bit/.style={draw=black!80, line width=0.45pt, minimum size=0.27cm, inner sep=0pt},
]
\definecolor{cnf}{RGB}{232, 131, 12}
\colorlet{cbel}{teal}
\colorlet{cbad}{red!75!black}
\colorlet{cok}{green!45!black}
\definecolor{zins}{RGB}{249, 244, 228}

\fill[zins] plot[smooth cycle, tension=0.75] coordinates {
  (0.25, 2.05) (0.7, 3.15) (2.1, 3.6) (3.7, 3.3) (4.4, 2.25) (4.05, 1.05) (2.6, 0.6) (0.95, 0.9)};
\foreach \x/\y in {0.85/2.65, 1.55/3.15, 3.1/3.3, 0.8/1.75, 1.45/1.2, 2.45/0.95, 3.4/1.0,
                   1.85/1.8, 1.7/2.5, 1.1/2.2} \node[inst] at (\x, \y) {};
\node[note] at (2.35, 0.32) {family of instances};

\node[circle, fill=black, inner sep=0pt, minimum size=0.2cm] (F) at (2.4, 2.8) {};
\node[circle, fill=cnf, inner sep=0pt, minimum size=0.2cm] (Fp) at (2.55, 1.65) {};
\node[lbl, anchor=south east] at ($(F)+(-0.05, 0.05)$) {$F$};
\node[lbl, anchor=north east] at ($(Fp)+(-0.05, -0.02)$) {$F'$};
\draw[plant, shorten >=1.5pt, shorten <=1.5pt] (F) -- (Fp);
\node[stepno, anchor=west] (s2) at (2.67, 2.22) {2};
\node[lbl, anchor=west] at ($(s2.east)+(0.02, 0)$) {modify $F$};

\foreach \v [count=\k from 0] in {1, 0, 1, 1, 0} {
  \ifnum\v=1 \node[bit, fill=cbel!45] (b\k) at ({6.3+0.27*\k}, 2.22) {};
  \else \node[bit, fill=white] (b\k) at ({6.3+0.27*\k}, 2.22) {}; \fi
}
\node[lbl, anchor=west] at ($(b4.east)+(0.03, 0)$) {$y$};
\node[lbl, text=cbad] at (6.84, 2.64) {violates $F$};
\node[lbl, text=cok] at (6.84, 1.8) {satisfies $F'$};

\draw[flow, shorten <=2pt] (F) to[out=12, in=168] ($(b0.west)+(-0.03, 0.085)$);
\draw[flow, shorten <=2pt] (Fp) to[out=-12, in=192] ($(b0.west)+(-0.03, -0.085)$);
\node[stepno] (s1) at (4.72, 3.14) {1};
\node[lbl, anchor=west] at ($(s1.east)+(0.02, 0)$) {attempt $F$};
\node[stepno] (s3) at (4.72, 1.28) {3};
\node[lbl, anchor=west] at ($(s3.east)+(0.02, 0)$) {train on $F'$};
\end{tikzpicture}}
  \caption{\textbf{Hindsight planting.}
    \stepno{1}~A slowly updated copy of the solver proposes an assignment $y$ that fails to satisfy $F$.
    \stepno{2}~Negating one literal per violated clause gives a formula $F'$ that $y$ satisfies.
    Here, formulas in the same family differ only in the signs of their literals.
    \stepno{3}~We train the solver on $F'$ with target $y$ (\cref{sec:unsupervised-training}).}
  \label{fig:hindsight-planting}
\end{wrapfigure}

\paragraph{Learning from failures.}
Suppose an assignment $y$ violates just one clause of a formula $F$.
It gives no certificate that $F$ is satisfiable. But it certifies a solution to each formula
obtained by negating one literal of that clause.
With \emph{hindsight planting} (\cref{fig:hindsight-planting}), we train the solver
on one such formula, using its own assignment as the target.
The construction works for any number of violated clauses.
On random SAT and Sudoku, we find evidence that what the solver learns on modified formulas
transfers to the originals (\cref{fig:training-targets}).
In 3-coloring, this transfer can fail if the repair breaks the graph encoding (\cref{sec:experiments-structured}).

\paragraph{Learning from self-reduction.}
We introduce \emph{self-reduc\-tion sampling} (SRS, \cref{sec:unsupervised-self-reduction})
to exploit SAT's \emph{self-reducibility}, a classical notion in computational complexity~\citep{schnorr1976optimal}.
During training, we pass solutions \emph{downward}.
Given a formula $F'$ and a satisfying assignment $y$ from hindsight planting, fix any $s$ of its
$n$ variables to their values in $y$. The remaining bits solve the restricted formula.
A single example thus labels all $\binom{n}{s}$ choices of variables to fix.
During search, we pass solutions \emph{upward}.
We try fixing variables of the original formula $F$ without knowing a solution.
If we solve the resulting subproblem, restoring the fixed bits gives a solution to $F$.

\paragraph{Scaling a local rule to larger formulas.}
CAssata assigns a cell to each literal occurrence in a formula in conjunctive normal form (CNF).
Two cells communicate if they share a clause or a variable (\cref{fig:architecture}).
All cells use the same update rule.
Thus, adding a clause introduces new cells---but no new parameters.

\begin{itemize}
  \item \textbf{The learned rule generalizes to larger formulas.}
  On random 3-SAT and satisfiable $k$-SAT at 500, 750 and 1{,}000 variables,
  even the lowest solve rate across five CAssata training runs exceeds every neural baseline
  we tested at $64$ steps per variable (\cref{fig:scaling,tab:training-seeds}).
  On $k$-SAT with 1{,}000 variables, the CAssata model trained with seed 0
  averages 91.9\% solved over five rollouts per instance, compared with
  2.8\% for QuerySAT and 0.2\% for NeuroSAT~\citep{selsam2019neurosat}, both retrained by us.
  \item \textbf{A single GPU rollout can outperform six-core CPU search on $k$-SAT.}
  On the 500 instances with 1{,}000 variables, one CAssata rollout on an RTX 4090 solves 498
  within one minute each, with a median time of 0.17\,s.
  The best classical solver we tested on the same workstation, YalSAT~\citep{yalsat} on six cores, solves 487
  with a median of 0.39\,s (\cref{tab:sr1000-solvers}).
  \item \textbf{Self-reduction reduces failures on hard Sudoku puzzles.}
  On the 500 highest-rated Sudoku-Extreme~\citep{wang2025hrm} test puzzles, switching from plain search
  to SRS at inference with the same learned rule reduces failures from 84 to 12 in 5{,}000 runs
  at 100{,}000 steps, although the median search takes longer (\cref{tab:srs}).
  With unit propagation~\citep{biere2021handbook} and a rule trained on 1{,}000 easy puzzles,
  CAssata solves the full Sudoku-Extreme test set (\cref{tab:sudoku}).
\end{itemize}
The structured problems also reveal limits of the method. On graph 3-coloring, training
on formulas repaired by literal flips fails in our pilot, whereas repairing the graph
itself lets the solver learn. On integer factorization, performance falls sharply
even within the training range (\cref{sec:experiments-structured}).

\section{Related Work}
\label{sec:related}
\paragraph{Classical solvers.}
Conflict-driven clause learning (CDCL)~\citep{marquessilva1999grasp} dominates on industrial instances
and is the core of widely used solvers such as Kissat~\citep{kissat}, CaDiCaL~\citep{cadical} and Glucose~\citep{glucose}.
On satisfiable random instances, stochastic local search such as probSAT~\citep{probsat} and YalSAT~\citep{yalsat} is often faster.

Many classical solvers implement sequential search on a CPU~\citep{prevot2021leveraging}.
Parallel solvers run diversified copies side by side, by seed racing~\citep{hoos1999towards}
or as parallel solvers that exchange learned clauses~\citep{painless, mallobsat}.
CAssata instead parallelizes a single search: each literal occurrence updates with probability $1/2$ per step.

On random $k$-SAT, survey propagation guides the search by identifying variables strongly biased
toward one value~\citep{mezard2002analytic,braunstein2005survey}.
Its backtracking variant revisits earlier choices as these biases change~\citep{marino2016backtracking}.
In CAssata, SRS fixes a randomly chosen variable for one stage of search, then returns to the full formula (\cref{sec:srs-cassata}).

\paragraph{Neural SAT solvers.}
On hard random constraint satisfaction benchmarks, \citet{skenderi2026benchmarking} found that classical heuristics outperformed the graph neural networks (GNNs) they tested.
NeuroSAT~\citep{selsam2019neurosat}, introduced in 2019, is a recurrent message-passing network on the literal-clause graph,
with one LSTM updating the literals and one the clauses. It is trained
as a SAT classifier on SAT/UNSAT pairs of $k$-SAT instances with 10 to 40 variables.
NeuroCore~\citep{selsam2019neurocore}, a simplified NeuroSAT, was trained to predict unsatisfiable cores
in SAT instances and guides CDCL solvers with its predictions, helping Glucose to solve 11\% more problems of the SAT Competition 2018\footnote{\url{https://satcompetition.github.io/}}.

Several solvers learn to search without solution labels.
\citet{amizadeh2019learning} use a differentiable relaxation of Circuit-SAT,
and QuerySAT~\citep{ozolins2022querysat} trains a recurrent GNN on a relaxation of CNF formulas.
\citet{yolcu2019learning} use reinforcement learning to choose which variable to flip in local search.
ANYCSP~\citep{tonshoff2023anycsp} resamples all variables at each step and earns a reward
whenever it satisfies more constraints than any previous assignment in the run.
On SATLIB 3-SAT instances with 50 to 250 variables~\citep{hoos2000satlib}, it solves
97\%--100\% with ten runs of 10{,}000 steps per instance.
Like ANYCSP, CAssata uses a recurrent GNN to propose complete assignments.
Hindsight planting turns even a failed proposal into a training target for a modified formula.

\paragraph{Recurrent reasoning and NCAs.}
Recurrent reasoning architectures apply the same network many times and solve harder problems by iterating longer at test time:
networks trained on small mazes extrapolate to larger ones~\citep{bansal2022endtoend},
and HRM~\citep{wang2025hrm} and TRM~\citep{jolicoeurmartineau2025less} learn hard Sudokus and mazes from 1{,}000 examples,
although \citet{hoover2026classical} caution that these puzzles can be solved by a learned classical energy alone.

NCAs~\citep{mordvintsev2020growing} learn one shared local update rule, trained by backpropagation through rollouts from a pool of earlier states.
They were introduced to grow and regenerate patterns and have been applied especially to
texture synthesis~\citep{niklasson2021selforganising, pajouheshgar2023dynca, pajouheshgar2024meshnca}.
Unlike a classical cellular automaton, their update rule is applied asynchronously to a random subset of cells
at each step, and they hold latent state that is driven by a residual update from a multilayer perceptron (MLP).
Recently, they have been applied to reasoning on ARC-AGI~\citep{guichard2025arcnca, xu2025neural}.
\citet{etcheverry2026reasoning} extend this to Sudoku and mazes, and show that NCA reasoning
generalizes well to larger grids and longer rollouts.
Graph NCAs~\citep{grattarola2021learning} replace the grid by an arbitrary graph and use a GNN as the update rule.
CAssata is a graph NCA on the literal occurrence graph of a CNF formula.
For Sudoku, \citet{etcheverry2026reasoning} place one cell at each grid location and
train against the digits of the solved puzzle. CAssata receives the Sudoku rules explicitly
as clauses. Its cells represent literal occurrences in those clauses, and it generates
its own training targets without access to the solved grids.

\paragraph{Learning from failed attempts.}
Hindsight experience replay~\citep{andrychowicz2017hindsight} and hindsight instruction relabeling~\citep{zhang2023wisdom}
use an outcome to identify a goal or instruction for which the attempt was successful.
In theorem proving, \citet{aygun2022proving} turn clauses derived in failed proof attempts into new conjectures
and train on the steps that proved them.
In hindsight planting, the assignment determines which constraints we change.
We train the solver on the modified formula using that assignment as the target.

\paragraph{Self-reducibility and learning.}
Self-reducibility has been studied in computational complexity theory since the
1970s~\citep{schnorr1976optimal,meyer1979frequency}, with applications ranging from
approximate counting~\citep{jerrum1986random} to cryptography~\citep{goldwasser1984probabilistic}.
More recently, \emph{random self-reducibility} has inspired approaches to mitigating
backdoors in learned models~\citep{goldwasser2025oblivious}, and \citet{erata2026learning}
study the problem of learning randomized self-reductions themselves.
\citet{xu2026formal} use \emph{downward self-reducibility} to study the computational
power of chain-of-thought reasoning.

Several approaches to learning to solve SAT can also be understood
in terms of downward self-reducibility~\citep{selsam2019neurocore,kurin2020can}.
To our knowledge, ours is the first work to explicitly exploit this property
to derive supervision from failed search attempts.
Making this connection explicit also suggests a general approach to learning to solve
search problems beyond SAT (\cref{sec:unsupervised-self-reduction}).

\section{Architecture}
\label{sec:architecture}
\begin{figure}[!ht]
  \centering
  \resizebox{\linewidth}{!}{\input{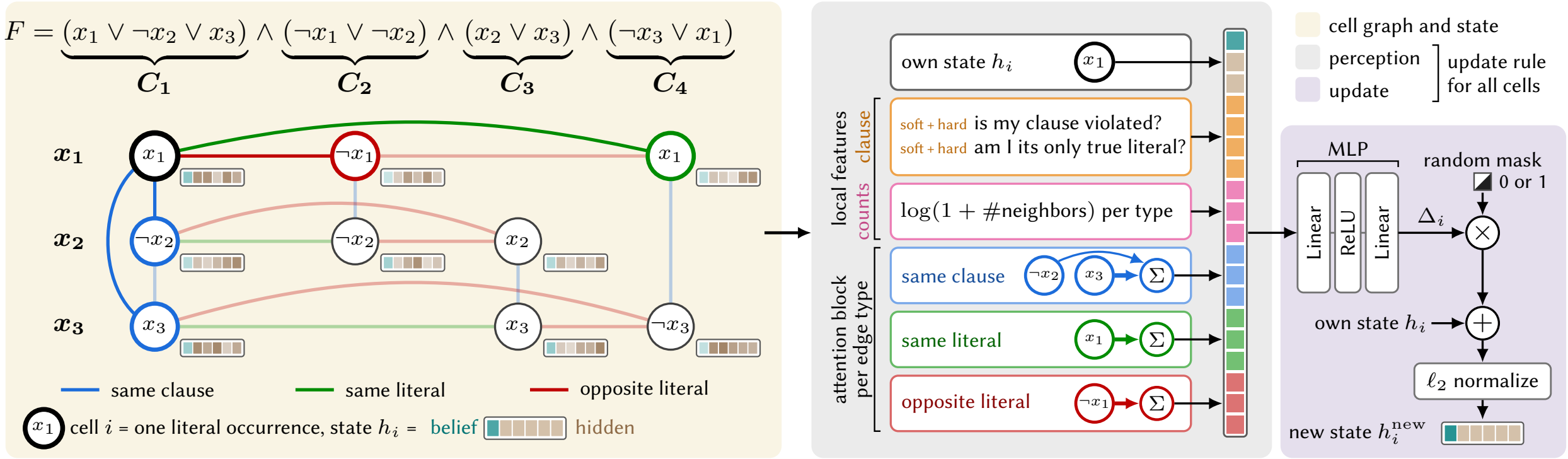}}
\caption{\textbf{CAssata and its update step.}
    Each cell represents one literal occurrence. Its first channel, the belief logit, encodes
    how likely it considers that literal to be true. The occurrences of each variable vote on its value.
    We compute \emph{soft} clause features from the mean votes and \emph{hard} features by rounding
    those means first. For each edge type, cell $i$ counts its neighbors on a $\log(1+\cdot)$ scale
    and uses attention to average their messages. An MLP combines these inputs with the cell's own
    state $h_i$ to propose a change $\Delta_i$. Each cell independently adds its proposed change
    with probability $1/2$ and normalizes its state to radius $R=5$.
    All cells read the states from the previous step.}
  \label{fig:architecture}
\end{figure}

CAssata represents a CNF formula $F$ by a graph with one cell per literal occurrence.
Two cells are neighbors if they share a clause, represent the same literal, or represent
opposite literals. These are the three edge types in \cref{fig:architecture}.
At each step, a random subset of cells updates in parallel using the states from the previous step.

\paragraph{From cell states to an assignment.}
The full state $h$ consists of $N$ cell states $h_i$, each with $C=16$ channels and Euclidean norm $R=5$.
Channel zero is the \emph{belief logit}. Applying the sigmoid $\sigma$ to $h_{i,0}$ gives
the cell's estimate that its literal is true. We initialize this logit to zero and draw the
remaining 15 channels uniformly on the sphere of radius $R$.
NeuroSAT~\citep{selsam2019neurosat} maintains separate beliefs for $x$ and $\neg x$.
In CAssata even two occurrences of the same literal can disagree.
We have neither used nor tested this disagreement as a signal of unsatisfiability.

To read out an assignment $a$, we ask each occurrence to vote on its variable.
Let $O(x)$ index the occurrences of $x$ in either polarity and let $\nu_i$ be 1 for a negated
occurrence and 0 otherwise. Negating the logit for $\neg x$ turns its belief into a vote for $x$.
For each variable with at least one occurrence, the mean vote and rounded value are
\begin{equation}
  \bar p_x = \frac{1}{|O(x)|} \sum_{i \in O(x)} \sigma\big((-1)^{\nu_i} h_{i,0}\big),
  \qquad
  a_x = \big[\, \bar p_x \ge \tfrac{1}{2} \,\big].
  \label{eq:readout}
\end{equation}
Here $[\cdot]$ is 1 if its condition holds and 0 otherwise.
Variables without occurrences can take either value.
Success requires that $a$ satisfy all clauses. Individual votes need not agree.

\paragraph{Local features.}
Besides its state, a cell reads seven features (\cref{fig:architecture}).
Treating the mean votes as independent Bernoulli probabilities gives two differentiable \emph{soft} features,
the probability that the cell's clause is violated, and the probability that the cell's literal is the only true literal of its clause.
Two \emph{hard} clause features are the corresponding binary indicators for the rounded assignment.
For each edge type $r$, let $\mathcal N_r(i)$ be the set of neighbors of cell $i$ along edges
of that type. The three remaining features are $\log(1+|\mathcal N_r(i)|)$, one per type.
We concatenate the seven features $f_i$ with the cell state to obtain
$\tilde h_i=[h_i;f_i]\in\mathbb R^D$, where $D=C+7$.
\Cref{sec:interventions} examines the effect of masking these features at test time.

\paragraph{Attention.}
The original graph neural cellular automaton of \citet{grattarola2021learning} sums
messages from its neighbors with equal weights. We learn how to weight each message
using only the sender's features and state. This is dot-product attention with a fixed query
$q$ and key matrix $K$. Since $q^\top K\tilde h_j=(K^\top q)^\top\tilde h_j$,
we learn the score vector $K^\top q$ directly.

For each edge type $r$ and each of its two heads $u$, we learn a score vector
$w^{r,u}\in\mathbb R^D$ and a value matrix $V^{r,u}\in\mathbb R^{d\times D}$, with $d=12$.
For $j\in\mathcal N_r(i)$, the attention weight and the resulting message at $i$ are
\begin{equation}
  \alpha_{ij}^{r,u} =
    \frac{\exp\big((w^{r,u})^\top \tilde h_j\big)}
         {\sum_{j'\in\mathcal N_r(i)} \exp\big((w^{r,u})^\top \tilde h_{j'}\big)},
  \qquad
  z_i^{r,u} = \sum_{j\in\mathcal N_r(i)} \alpha_{ij}^{r,u}\,V^{r,u}\tilde h_j.
\end{equation}
An empty neighborhood contributes the zero vector.
Since scores depend only on the sender, we can sum the unnormalized weights and weighted
values once per clause and per literal. For same-clause and same-literal edges, cell $i$ excludes
its own term from both sums before division. For opposite-literal edges it uses the sums for the
complementary literal directly. This takes linear time in the number of occurrences.

One update can depend on cells more than one edge away.
To compute a sender's clause features we first pool votes by variable and then combine them within the clause.
Attention can pass those features across a third edge in the same update.

\paragraph{Updating the state.}
We concatenate $\tilde h_i$ with all messages $z_i^{r,u}$ and feed the result to a shared MLP
with one hidden layer of 256 ReLU units. Its output $\Delta_i$ is a proposed change to $h_i$.
Independently for each cell and step, we draw $m_i\sim\mathrm{Bernoulli}(1/2)$ and set
\[
  v_i = h_i + m_i\Delta_i,\qquad h_i^{\mathrm{new}} = R\,\frac{v_i}{\|v_i\|_2}.
\]
Thus a cell with $m_i=0$ retains its state. We normalize the full state to a sphere of radius
$R=5$, so a larger absolute belief logit leaves less norm for the hidden channels.
AKOrN~\citep{miyato2025akorn} and the NCAs of \citet{etcheverry2026reasoning}
apply sphere normalization to groups of channels separately.

\Cref{tab:architecture} lists the dimensions of the model.

\subsection{Loss and Training}
\label{sec:architecture-loss}

Given a target assignment $y$, we train each occurrence $i$ to predict the value of its
variable $x(i)$. We use soft targets with logit magnitude $\tau=4.5<R$.
Matching the target leaves $\sqrt{R^2-\tau^2}$ of the cell's norm for the hidden channels.
The belief logit itself can still range from $-R$ to $R$.

For a predicted probability $p$ and target probability $q$, write
$\BCE(p,q)=-q\log p-(1-q)\log(1-p)$ for binary cross-entropy.
We average over cells to obtain
\begin{equation}
  \mathcal{L} = \frac{1}{N} \sum_{i=1}^{N} \BCE\Big(\sigma\big((-1)^{\nu_i} h_{i,0}\big),\; \sigma\big(\tau\,(2y_{x(i)} - 1)\big)\Big).
  \label{eq:loss}
\end{equation}
Gradient flows from end states to the start of the rollout via backpropagation through time.

Following \citet{mordvintsev2020growing}, we draw each batch from a pool of training instances.
At each step we replace a fraction of the batch with new instances. We retire a sampled instance
when the solver being trained solves the original formula (\cref{sec:pool-repair}).
The state of an instance can carry information across training steps.
We detach it between draws, so gradients span only the current draw.

\section{Learning from Search without Solution Labels}
\label{sec:unsupervised}
Where does the target $y$ in \cref{eq:loss} come from before the solver finds its first solution?
A standard way to generate satisfiable instances is to choose an assignment first and
then generate constraints it satisfies~\citep{flaxman2008spectral,krzakala2009hiding}.
This is called \emph{planting} or \emph{hiding} a solution~\citep{barthel2002hiding,achlioptas2005hiding}.

In \emph{hindsight planting}, we start with an existing formula $F$.
We call the solver being trained the \emph{student} and use a slowly updated copy,
the \emph{teacher}, to search $F$. If the teacher's assignment $y$ fails, we plant
it in $F$ by repairing the constraints it violates. This gives a formula $F'$ that $y$ satisfies.
We use \emph{self-reduction sampling} (SRS) to obtain further training examples from $(F',y)$
and to search for a solution to $F$ itself. Our main 3-coloring model uses planting alone.

\begin{figure}[!ht]
  \centering
  \resizebox{\linewidth}{!}{\input{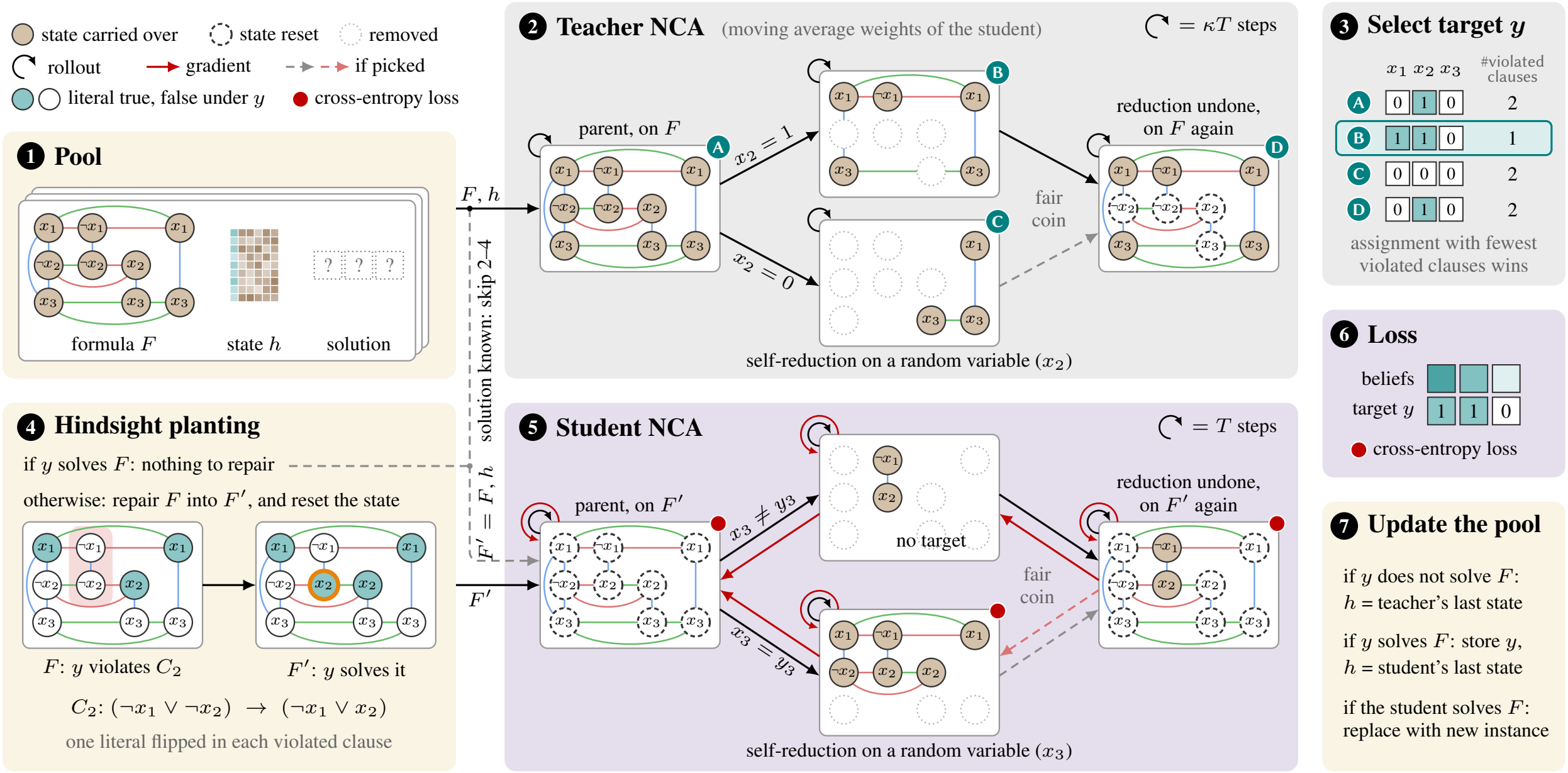}}
  \caption{    
\textbf{Hindsight planting and self-reduction sampling in one training step.}
    Teacher and student independently choose which variable to fix and which branch to carry back.
    \stepno{1}~The pool holds, per instance, the formula $F$, its state $h$ and, once found, a solution $y$.
    \stepno{2}~If a solution is stored, skip to step~5 with $F'=F$. Otherwise the teacher continues from $h$ without gradients, using an exponential moving average of the student's weights.
    \stepno{3}~Among the readouts at A--D, we choose the assignment $y$ that violates the fewest clauses of $F$.
    \stepno{4}~If $y$ does not solve $F$, flip a literal in each violated clause, which gives $F'$ with solution $y$.
    \stepno{5}~The student rolls out on $F'$, starting from $h$ if $F = F'$, or from a reset state otherwise.
    \stepno{6}~The student incurs a cross-entropy loss at the parent, the branch fixing $x$ to $y_x$, and the undo.
    The other branch can receive a gradient only through the undo.
    \stepno{7}~As long as the teacher does not solve, the teacher updates $h$ in the pool with its end state.
    Otherwise, the student updates the pool with its own end state, until solved.
    }
  \label{fig:unsupervised-self-reduction}
\end{figure}

\Cref{fig:unsupervised-self-reduction} shows one training step with SRS.
A \emph{stage} runs the update rule on a fixed formula for $T$ steps for the student
or $\kappa T$ steps for the teacher. After a stage on the full formula (the \emph{parent}),
we pick a variable $x$ and consider the two \emph{branches} obtained by fixing $x$ to 0 or 1.
The \emph{undo} resumes search on the full formula using the surviving cell states
from one branch (\cref{sec:srs-cassata}).

\subsection{Hindsight Planting}
\label{sec:unsupervised-training}
The teacher searches $F$ without gradients, starting from its pooled state $h$.
The teacher's weights $\overline{\theta}$ are a bias-corrected exponential moving average (EMA)
of the student's weights $\theta$, with decay 0.95~\citep{tarvainen2017mean}.
With SRS, it first reads out an assignment at the end of the parent stage.
If that solves $F$, it stops. Otherwise it also considers the two branch readouts,
extended by the fixed bit, and the readout after undoing the restriction.
It selects the assignment $y$ violating the fewest clauses of $F$.
In a \emph{plain rollout}, the teacher stays on $F$ and uses only the final readout.
We set the stage length multiplier $\kappa$ to 3 on random SAT and Sudoku and to 2 on integer factorization and coloring.

\paragraph{What planting guarantees.}
Except on 3-coloring, we negate one uniformly chosen literal occurrence in each clause that $y$ violates.
Every literal in such a clause was false, so the changed clause is true under $y$.
All other clauses are untouched. Thus $y$ satisfies the resulting $F'$.
The number of signs we change is exactly the number of clauses that $y$ violates.
This is the minimum possible for this fixed $y$ among changes to occurrence signs alone,
since each violated clause needs at least one change.
Even a single edit need not mean that $y$ is near a solution of $F$.
For example, take the unit clause $x_1$ and the implications $x_i\Rightarrow x_{i+1}$ for $1\le i<n$.
The all-zero assignment violates only the unit clause, yet the unique solution is all ones.

How closely do the student's inputs track the formulas in the current training pool?
Draw $F$ from the pool and let $F'$ be the formula the student receives. For any set of formulas $A$,
\[
  \big|\Pr[F'\in A]-\Pr[F\in A]\big| \leq \Pr[F'\ne F],
\]
since membership can differ only on draws that require a change.
The pool can overrepresent difficult instances, and the bound says nothing about how well
the student will solve fresh instances.
Naively planted formulas are known to be biased towards the hidden assignment~\citep{achlioptas2005hiding}.
Our repair is subject to a similar bias, but only in the clauses it changes.

\paragraph{Which formula persists.}
If $y$ solves $F$, we store $y$ and train the student on $F$ starting from $h$.
While $y$ is stored, we skip the teacher on subsequent draws.
The student continues from its own last state until it solves $F$ or the instance is refreshed.
If $y$ fails to solve $F$, the student starts fresh on the repaired formula.
We discard the repaired formula after the update and keep the teacher's final state on $F$
for the next attempt. Thus repeated failures can supply new training examples without
ever replacing the original problem in the pool.
Over the last 100 training steps, the fraction of the batch requiring repair averages
1.5\% on $k$-SAT, 4.8\% on 3-SAT, 30.7\% on Sudoku and 81.3\% on integer factorization
(\cref{fig:training-targets}).

\paragraph{Preserving the problem in 3-coloring.}
Our encoding assigns one Boolean variable to each vertex--color pair. It requires exactly one
color per vertex and forbids adjacent vertices from sharing a color.
Leaving a vertex uncolored violates just its clause requiring a color and avoids every incident conflict.
Flipping a literal in the violated clause makes the all-false choice for that vertex legal.
Indeed, if every vertex is uncolored, the same all-false assignment solves every formula obtained
by this repair, regardless of the graph.
We instead assign one color to each vertex and rewire edges whose endpoints have the same color.
The resulting graph admits the chosen coloring, though its connectivity and edge count can change.
On both original and repaired graphs, we minimize the loss over the six permutations of the
target colors independently in each connected component (\cref{sec:pool-repair}).

\subsection{Self-Reduction Sampling (SRS)}
\label{sec:unsupervised-self-reduction}

A single satisfying assignment to a formula on $n$ variables implicitly labels a family
of smaller instances. Pick any $s$ variables to fix. The assignment tells us which
of the $2^s$ branches contains that particular solution, and its remaining $n-s$ bits
solve the subproblem on that branch.

\paragraph{Self-reducibility of a search problem.}
Write $\mathcal R(I,y)$ if $y$ is a solution (a \emph{witness}) to instance $I$.
We use the following form of downward self-reducibility, adapted from
\citet{schnorr1976optimal} and \citet[Sec.~6]{jerrum1986random}.
Let $U$ index the coordinates of witnesses to $I$.
A partial assignment $\rho$ fixes the coordinates in a nonempty set $S\subseteq U$.
We require a polynomial-time procedure that, given $I$ and $\rho$, constructs an instance
$I|_\rho$ of the same problem on the remaining coordinates $\bar S=U\setminus S$.
For every assignment $z$ to $\bar S$, we require
\begin{equation}
  \mathcal R(I,\rho\cup z) \quad\Longleftrightarrow\quad \mathcal R(I|_\rho,z).
  \label{eq:witness-restriction}
\end{equation}
Here $\rho\cup z$ combines assignments on disjoint sets of coordinates.
For SAT, we delete clauses satisfied by $\rho$ and remove falsified literals from the remaining
clauses. An empty clause makes the restriction unsatisfiable. Unfixed variables that disappear
can take either value. When $\rho$ fixes only $x$ to $v$, we write $F|_{x=v}$.

\paragraph{Sampling subinstances.}
In \emph{self-reduction sampling}, we draw a set $S$ of coordinates and construct
one or more restrictions $I|_\rho$ by assigning values to $S$. We use each implication in \cref{eq:witness-restriction}.

\emph{Training transfers witnesses downward.}
Given a training example $(I,y)$, let $\rho=y_S$ be the restriction of $y$ to $S$.
Reading \cref{eq:witness-restriction} from left to right gives another labeled example
$(I|_\rho,y_{\bar S})$ without calling a solver.
For SAT one witness thus labels all $\binom{n}{s}$ choices of $s=|S|$ variables,
though different choices may yield the same simplified formula.

\emph{Search transfers witnesses upward.}
Given only $I$, we can try any partial assignment $\rho$ on $S$.
If the solver finds a witness $z$ for $I|_\rho$, reading \cref{eq:witness-restriction}
from right to left gives a witness $\rho\cup z$ for $I$.
Even if $I$ has a solution, a particular choice of $\rho$ may leave none.
An unsuccessful search on that branch does not rule out a solution there.

\paragraph{SRS in CAssata.}
We sample one variable at a time. In branch B of \cref{fig:unsupervised-self-reduction},
the teacher fixes $x_2=1$ in $F$ and lifts its candidate $(x_1,x_3)=(1,0)$ to $y=(1,1,0)$.
Even when the candidate fails, lifting preserves the number of violated clauses.
The fixed bit satisfies every deleted clause and falsifies every literal removed from a surviving clause.
Here $y$ violates just $\neg x_1\lor\neg x_2$, which planting changes to $\neg x_1\lor x_2$.
On the repaired formula $F'$, the student samples $x_3$ and fixes it to $y_3=0$,
obtaining the target $(1,1)$ on the remaining variables.
CAssata can also carry the state of an unfinished search back to the full formula.
We describe this additional step in \cref{sec:srs-cassata} and evaluate SRS at inference in \cref{sec:srs-test}.

\section{Experimental Setup}
\label{sec:setup}
We describe the problem families, model selection and evaluation protocols for \cref{sec:experiments}.

\subsection{Problem Families}
\label{sec:setup-problems}

All training inputs are satisfiable CNF formulas. By \emph{label-free} we mean that
the training loss uses no externally supplied satisfying assignments.
Data generation can still require a complete solver. We use satisfiability checks to generate
$k$-SAT, to retain only satisfiable training formulas for 3-SAT and to filter graphs for 3-colorability.
The threshold 3-SAT test sets are unfiltered (\cref{sec:experiments-scaling}).

If not stated otherwise, the NCA was trained on the same problem family it is tested on, although
problem sizes and difficulty, such as the clause-to-variable ratio on 3-SAT, can differ.

We call a family random if its clauses are drawn at random ($k$-SAT and 3-SAT),
and structured if its CNF encodes another problem: the combinatorial problems 3-coloring and Sudoku, and the arithmetic problem of integer factorization.
The two are the ends of a spectrum, as structured instances can still contain randomness:
we sample random graphs for 3-coloring and products of two random primes for integer factorization.

We summarize the training and evaluation ranges in \cref{tab:data}.
\paragraph{\texorpdfstring{$k$}{k}-SAT.}
In $k$-SAT, each clause contains at most $k$ literals.
We use NeuroSAT's SR($n$) distribution~\citep{selsam2019neurosat}, where $k$ is the maximum
clause length in a formula and can vary from one instance to the next.
We follow QuerySAT~\citep{ozolins2022querysat} in calling this family $k$-SAT.
We start with $n$ variables and add random clauses until the formula becomes unsatisfiable.
Flipping one literal of the last clause then makes it satisfiable again.
For each clause we independently draw its length $\ell = \min(n,1 + B + G)$, with $B \sim \mathrm{Bernoulli}(0.7)$ and $G \sim \mathrm{Geometric}(0.4)$, the number of trials up to and including the first success ($G \ge 1$).
The mean before truncation is $4.2$.
The variables of a clause are drawn uniformly without replacement, and each is negated independently with probability $1/2$.

\paragraph{3-SAT.}
Uniform random 3-SAT with the clause count $m$ at the satisfiability threshold
$m = \lfloor 4.258\,n + 58.26\,n^{-2/3} \rfloor$~\citep{crawford1996experimental}, an empirical estimate of the point where half the formulas are satisfiable.
The variables of a clause are drawn uniformly without replacement, and each is negated independently with probability $1/2$.

\paragraph{3-coloring.}
We encode 3-coloring using CNFgen~\citep{lauria2017cnfgen}.
Let $\mathcal V$ denote the vertex set of the sampled graph.
For training we use the three-color case of QuerySAT's generator, which allows three to
five colors~\citep{ozolins2022querysat}. We draw graphs from $G(|\mathcal V|,p)$ with $p=1.2\ln(|\mathcal V|)/|\mathcal V|+0.05$,
conditioned on connectivity and 3-colorability. We then append one isolated vertex,
which we exclude from the reported vertex count.
We evaluate on two families of graphs using the same encoding.
(1) The ``flat'' graph coloring sets of SATLIB~\citep{hoos2000satlib}: graphs with 30 to 200 vertices from Culberson's
flat graph generator~\citep{culberson1996exploring}. Edges are only added between three hidden color classes in equal proportions,
spread evenly over the vertices, so every instance is satisfiable. The edge counts lie in the region that is hard for
coloring heuristics (average degree 4.8 at 200 vertices).
(2) Threshold graphs: uniform random graphs conditioned on 3-colorability, with $|\mathcal{V}|$ vertices and $\mathrm{round}(4.687\,\frac{|\mathcal{V}|}{2})$ edges, the
3-colorability threshold of random graphs~\citep{zdeborova2007phase}.

\paragraph{Sudoku.}
Puzzles of Sudoku-Extreme, a collection of easy and very hard $9 \times 9$ Sudokus, introduced
by \citet{wang2025hrm} to benchmark their Hierarchical Reasoning Model architecture.
A puzzle's rating is determined by the number of backtracking steps the Sudoku solver
\textit{tdoku}\footnote{\url{https://github.com/t-dillon/tdoku}}
performs to solve the puzzle, with 385 as the rating of the hardest Sudoku in the test set.
We convert those into a CNF formula, encoded with clauses per cell, row, column and box.
Each variable represents a digit choice for a cell
in the $9 \times 9$ Sudoku grid, resulting in an upper bound of $9^3 = 729$ variables (for an empty grid).
The formula is preprocessed with unit propagation once, which fixes digits implied by successive unit clauses and removes the clauses this satisfies,
leaving a smaller formula.
Unit propagation alone solves most puzzles of rating 0 and two of rating 1 in the Sudoku-Extreme test split.
We run CAssata on the remaining 375{,}497 puzzles.

\paragraph{Integer factorization.}
We restrict the inputs to semiprimes $M=pq$, where $p$ and $q$ are random $b$-bit primes.
We use a Tseitin encoding~\citep{tseitin1970complexity} of an array multiplier in CNF
and fix its output to $M$.
Preprocessing with unit propagation removes known bits directly to focus on solving the hard part in
a compressed form.
If $p\neq q$, commutativity gives the instance two solutions.

\begin{table}[!ht]
  \centering
  \begin{tabular}{lll}
    \toprule
    Family & Training & Evaluation \\
    \midrule
    $k$-SAT & $n \in [10, 100]$ & $n \in \{100, 200, 300, 400, 500, 750, 1{,}000\}$ \\
    \rowstripe 3-SAT & $n \in [5, 100]$ & $n \in \{100, 200, 300, 400, 500, 750, 1{,}000\}$ \\
    3-coloring & $|\mathcal{V}| \in [4,40]$ plus one isolate & SATLIB flat: $|\mathcal{V}| \in \{30, 50, 75, 100, 125, 150, 175, 200\}$; \\
     & & threshold: $|\mathcal{V}| \in \{300, 400\}$, and 600 for solve times \\
    \rowstripe Sudoku & 1{,}000 puzzles of ratings 1--6 & ratings 0--385 (test split after unit propagation) \\
    Integer factorization & $b \in [6, 10]$ & $b \in \{5, \dots, 12\}$ \\
    \bottomrule
  \end{tabular}
  \caption{Training and evaluation ranges, with $n$ the number of variables, $|\mathcal{V}|$ the number of vertices and $b$ the bits per prime.}
  \label{tab:data}
\end{table}

\subsection{Training}
\label{sec:setup-training}
All models have 30K parameters. \Cref{tab:architecture,tab:training-config} give the architecture and training configuration.
Training the 3-SAT model would take about 7.0\,h on an NVIDIA RTX 4060 Laptop GPU (extrapolated) and uses 3.7\,GB of its 8\,GB memory.
\Cref{app:training} in \cref{sec:appendix} lists the training times of all models.
We use seed 0, batch size 512 and an initial learning rate of $10^{-3}$ for the main runs.
For evaluation we use an EMA of the student weights with decay 0.99, separate from the teacher's EMA.
At each optimizer step we draw the student stage length $T$ uniformly from the integers
48--54 (64--72 for 3-coloring) and use it throughout the batch.
We train the two random SAT models for 10{,}000 optimizer steps each and the integer factorization
model for 16{,}000.

For 3-coloring, we used the 300- and 400-vertex threshold graphs in \cref{tab:3color} for validation,
selecting the model trained for 5{,}000 steps without SRS over the one trained for 10{,}000 steps
with SRS (\cref{sec:training-seeds}).
For Sudoku, we selected the 13{,}000-step checkpoint, which solved all 600 validation puzzles:
the 100 highest-rated puzzles in the Sudoku-Extreme test split and 500 sampled uniformly from it.
We include these puzzles in the results for the full split.

We distinguish training runs from repeated stochastic rollouts of a fixed model.
On unfiltered 3-SAT with 1{,}000 variables, the five training runs range from 31.1\% to 43.5\%
solved, each averaged over five rollouts (\cref{tab:training-seeds}).
The standard deviations across rollouts for the lowest and highest scoring models
are 0.5 and 0.4 percentage points, respectively.

\subsection{Inference}
\label{sec:setup-inference}

Batched inference can be used to solve multiple instances in parallel on the GPU.
Readout can happen after any step. By default, we read out the assignment every 4 steps
and stop at the first one that satisfies the formula.
The assignment need not remain satisfying after that check.

We differentiate between two types of inference runs, SRS rollout and plain rollout.
The plain rollout iterates the update rule on $F$ without reductions.
\Cref{sec:search-dynamics} shows the trajectory of both rollout types on the same instance.
Unless specified otherwise, models trained with SRS use it at inference, and the 3-coloring
model uses a plain rollout. After an initial stage on $F$, SRS repeats the restriction and undo of
\cref{sec:srs-cassata}. A solution of $F|_{x=v}$ extends to one of $F$
by setting $x=v$ and assigning arbitrary values to any other variables that disappeared.
When both branches advance by one update, we charge two steps, even if the hardware executes them in parallel.
We spend any budget too short for another pair of branches on $F$.
In the speed comparison we run only the branch selected for the undo (\cref{sec:experiments-speed}).
By default we set the stage length to the maximum teacher stage length in training,
$3\cdot54=162$ updates for random SAT and Sudoku, and $2\cdot54=108$ for integer factorization.

\subsection{Baselines}
\label{sec:setup-baselines}

\paragraph{Neural Solvers.}
We could not find original weights for $k$-SAT and 3-SAT for the neural solvers QuerySAT~\citep{ozolins2022querysat}, NeuroSAT~\citep{selsam2019neurosat} and ANYCSP~\citep{tonshoff2023anycsp},
so we train them using their published code and the hyperparameters of their papers, one training run per model.
\cref{app:baselines} in \cref{sec:appendix-baselines} compares
the retrained baselines with the results reported in their papers.

For better comparability on $k$-SAT, we set the training range for $k$-SAT to 10--100 variables,
instead of 10--40 for NeuroSAT and 3--100 for QuerySAT.
On 3-SAT, QuerySAT keeps its original range of 5--100 variables.
NeuroSAT is trained for double the steps of its original paper to account for the larger training range.
ANYCSP is trained on its native distribution without change.

\paragraph{Classical Solvers.} We choose a mix of common and state-of-the-art solvers, using their native implementations
and default settings if not stated otherwise.
As stochastic local search solvers, we run probSAT~\citep{probsat}, YalSAT~\citep{yalsat} and Sparrow2Riss~\citep{sparrow2riss}.
YalSAT and Sparrow2Riss are the winners of the last two random tracks of the SAT Competition, in 2017\footnote{\url{https://satcompetition.github.io/}} and 2018~\citep{heule2019satcomp2018}.
probSAT repeatedly picks a random unsatisfied clause and flips one of its variables with a probability that decreases with its break value,
the number of satisfied clauses the flip would make unsatisfied.
We set its parameters to the best-performing preset for single rollouts on the $k$-SAT distribution we compare it on.
YalSAT extends it with restarts that return to its best assignment so far and change the probSAT parameters.
Sparrow2Riss simplifies the formula with Coprocessor~\citep{manthey2012coprocessor}, runs the clause-weighting local search Sparrow~\citep{balint2010sparrow},
and falls back to the Glucose-based CDCL solver Riss if Sparrow fails.

As CDCL references, we run Kissat~\citep{kissat} with its preset for satisfiable instances and Glucose 4.2.1~\citep{glucose} with its default preprocessing.
In the single-rollout comparison, each solver runs on one core.

For solving on all CPU cores, we run YalSAT and probSAT with seed racing: independent runs, one seed per core, of which the first to finish counts.
We also add the winners of the parallel track of the SAT Competitions 2024 and 2025, Painless~\citep{painless} and MallobSat~\citep{mallobsat}.
Painless is a framework for building parallel portfolio solvers, and MallobSat is a parallel clause-sharing solver.
Both run diversified sequential solvers in parallel threads that exchange learned clauses.
We run Painless in the configuration of PL-PRS-Kissat~\citep{plprskissat}, its entry that won the SAT-only ranking of the 2025 parallel track,
and MallobSat with its competition setup of search-only Kissat threads and a few YalSAT threads,
both with one thread per physical core.

\subsection{Hardware and Implementation}
\label{sec:setup-hardware}

Experiments were run on consumer and server hardware.
The solving speed comparison (\cref{sec:experiments-speed}) uses one workstation with an NVIDIA RTX 4090 (24\,GB) and an AMD Ryzen 5 5600G (6 cores),
and for the parallel CPU solvers additionally an Intel Xeon 6767P server CPU (64 cores).
Where stated, we also run CAssata on a laptop with an NVIDIA RTX 4060 Laptop GPU (8\,GB). The main checkpoints use NVIDIA A100 GPUs except for 3-coloring, which uses an H200 (\cref{app:training}).
Parallel solvers use all CPU cores, one thread per core.
In timed comparisons, the solve time of CAssata covers building the graph and the whole search, excluding loading the model.
For Painless and MallobSat we report the solve time they print, which excludes process start-up too.

All training and every NCA timing use fused CUDA kernels:
the update MLP runs in bfloat16 on tensor cores, everything else in fp32.
The timed solver reads out and checks for a solution every 4 steps.
The kernels are built with CUDA 12.6 on the laptop and CUDA 13.0 on the workstation.

We plan to release our code, trained models, and experimental data in January 2027.

\section{Experiments}
\label{sec:experiments}
We compare wall time with classical solvers and scaling in instance size with neural solvers.
We then isolate the effect of SRS at inference and evaluate the method on three structured families.

\subsection{\texorpdfstring{$k$}{k}-SAT Solving Speed Compared to Algorithmic Solvers}
\label{sec:experiments-speed}

\begin{table}[!ht]
  \centering
  \small
  \begin{tabular}{llrrrr}
\toprule
Solver & Hardware & Solved (\%) & P5 (s) & P50 (s) & P95 (s) \\
\midrule
\multicolumn{6}{l}{\textbf{One rollout / one core}} \\
\rowcolor{solverCAssata!18}CAssata & RTX 4090 & \textbf{99.6}\pmse{0.3} & \textbf{0.01} & \textbf{0.17} & \textbf{6.06} \\
\rowcolor{solverCAssata!18}CAssata & RTX 4060 Laptop & 99.2\pmse{0.4} & 0.03 & 0.33 & 12.5 \\
\rowcolor{solverYalSAT!18}YalSAT & Ryzen 5 5600G, 1 core & 88.8\pmse{1.4} & 0.10 & 2.57 & ${>}60$ \\
\rowcolor{solverprobSAT!18}probSAT & Ryzen 5 5600G, 1 core & 71.0\pmse{2.0} & 0.04 & 4.54 & ${>}60$ \\
Sparrow2Riss & Ryzen 5 5600G, 1 core & 81.6\pmse{1.7} & 1.55 & 11.1 & ${>}60$ \\
\rowstripe Kissat & Ryzen 5 5600G, 1 core & 85.0\pmse{1.6} & 0.37 & 7.19 & ${>}60$ \\
Glucose & Ryzen 5 5600G, 1 core & 44.4\pmse{2.2} & 1.93 & ${>}60$ & ${>}60$ \\
\midrule
\multicolumn{6}{l}{\textbf{Parallel rollouts / all cores used}} \\
\rowcolor{solverCAssata!18}CAssata & RTX 4090, 6 rollouts & 99.8\pmse{0.2} & \textbf{0.02} & 0.12 & 2.03 \\
\rowcolor{solverCAssata!18}CAssata & RTX 4090, 12 rollouts & \textbf{100.0}\phantom{\pmse{0.0}} & 0.03 & 0.14 & 2.68 \\
\addlinespace
\rowcolor{solverYalSAT!18}YalSAT & Ryzen 5 5600G, 6 cores & 97.4\pmse{0.7} & \textbf{0.02} & 0.39 & 30.5 \\
\rowcolor{solverprobSAT!18}probSAT & Ryzen 5 5600G, 6 cores & 83.0\pmse{1.7} & 0.02 & 0.83 & ${>}60$ \\
\rowcolor{solverMallobSat!18}MallobSat & Ryzen 5 5600G, 6 cores & 96.8\pmse{0.8} & 0.60 & 2.15 & 35.3 \\
\rowcolor{solverPainless!18}Painless & Ryzen 5 5600G, 6 cores & 97.2\pmse{0.7} & 0.31 & 1.78 & 33.5 \\
\addlinespace
\rowcolor{solverYalSAT!18}YalSAT & Xeon 6767P, 64 cores & \textbf{100.0}\phantom{\pmse{0.0}} & \textbf{0.02} & \textbf{0.08} & \textbf{2.00} \\
\rowcolor{solverprobSAT!18}probSAT & Xeon 6767P, 64 cores & 93.4\pmse{1.1} & \textbf{0.02} & 0.16 & ${>}60$ \\
\rowcolor{solverMallobSat!18}MallobSat & Xeon 6767P, 64 cores & \textbf{100.0}\phantom{\pmse{0.0}} & 0.15 & 0.63 & 2.88 \\
\rowcolor{solverPainless!18}Painless & Xeon 6767P, 64 cores & \textbf{100.0}\phantom{\pmse{0.0}} & 0.46 & 1.19 & 3.09 \\
\bottomrule
\end{tabular}
\caption{\textbf{$k$-SAT with 1{,}000 variables}. One-minute limit per instance: share of instances solved, and the time by which 5\%, 50\% and 95\% of them are solved (P5, P50, P95). The $\pm$ is the binomial standard error of the solved share over the instances. All run on the same 500 instances. The RTX 4090 and the Ryzen 5 5600G are in the same workstation. CAssata's SRS rollouts are on a single branch at a time.
  See \cref{sec:appendix-results}, \cref{fig:sr1000-solvers} for solve rate plots over time.}
  \label{tab:sr1000-solvers}
\end{table}

We time one family of satisfiable formulas, the $k$-SAT distribution introduced by NeuroSAT.
We compare the GPU implementation of CAssata with CPU solvers on the same workstation,
including versions that use all six physical cores~\citep{lee2010debunking}.
We also report laptop GPU and 64-core server CPU results separately.
These are hardware-specific comparisons. We have no general exchange rate between CPU cores and a GPU.
On the workstation, one CAssata rollout solves more instances within one minute than any CPU configuration
we tested (\cref{tab:sr1000-solvers}).
At the 95th percentile, six parallel rollouts take 2.03\,s versus 30.5\,s for six racing YalSAT seeds.

Our NCA was trained via hindsight planting with SRS rollout on satisfiable $k$-SAT with 10--100 variables
and is tested on satisfiable $k$-SAT with 1{,}000 variables.
These instances have a clause-to-variable ratio of around 5.4 and are, by construction, one literal away from unsatisfiable,
a consequence of the stopping rule in the generator.
We compare the solve rate within a one-minute wall time budget per instance. CAssata and all solvers get the same 500 instances.
Solve time is the wall time from handing a solver the formula to a satisfying assignment, one instance at a time.
At test time, CAssata uses a stage length of 384 steps in this experiment.
We chose this value instead of the maximum teacher rollout length of training (162 steps) to give
the model more time to build hidden state before the next reduction or undo while decreasing
the graph rebuilding overhead through less frequent reductions. We do not claim this to be an optimal choice.
To save further time, we only run the branch of a reduction that the undo continues from, instead of both.

Within the one-minute budget, CAssata solves 498 of the 500 instances with a single rollout and 499 with 6 parallel rollouts.
With our fused kernel, an inference step on one 1{,}000-variable $k$-SAT instance
takes around 56\,$\mu$s on the RTX 4090 (\cref{sec:appendix-results}, \cref{tab:nca-step-time}).
This allows for running about 1.1 million steps in one minute,
orders of magnitude longer than the rollouts we backpropagate through,
while operating on problem sets that are an order of magnitude larger than the maximum size seen in training.
With 6 rollouts, the median solve time is 0.12\,s, compared with 0.39\,s for YalSAT on all 6 cores.
A single rollout on an RTX 4060 Laptop GPU still solves 496 of the 500 instances, with a median of 0.33\,s.
Among the CPU solvers, racing YalSAT has the lowest median and P95 on both machines.
At the fifth percentile on six cores, probSAT and YalSAT both round to 0.02\,s.

To utilize more of the parallel compute of the GPU, similar to seed racing, we run 6 independent rollouts of an instance in one batch, and the instance is solved when the first one solves it.
A step of 6 rollouts takes 148\,$\mu$s against 56\,$\mu$s for a single rollout, which amounts to 2.2$\times$ as many steps in total per minute (\cref{sec:appendix-results}, \cref{tab:nca-step-time}).
The P95 drops from 6.1\,s to 2.0\,s, the median only from 0.17\,s to 0.12\,s.
With 12 rollouts, CAssata solves 100\% of the instances, but each step takes longer, so the solve times do not improve further.
Parallel rollouts also only scale partially, as with SRS, graph rebuilding introduces latency overhead that scales with batch size.

On the server CPU (Xeon 6767P, 64 cores), local search scales well with seed racing and overtakes CAssata.
With one seed on each of the 64 cores, YalSAT solves all 500 instances. 
Compared to CAssata with 6 rollouts on the workstation, it is faster at the median (0.08\,s against 0.12\,s) and has a similar P95 (2.00\,s against 2.03\,s).
Painless and MallobSat also solve all instances on 64 cores, but are slower than CAssata at every reported percentile.

\subsection{Scaling to Out-of-Distribution Sizes on Random SAT}
\label{sec:experiments-scaling}

This experiment shows its scaling behavior for larger instances and compares it to the leading neural solvers ANYCSP~\citep{tonshoff2023anycsp}
and QuerySAT~\citep{ozolins2022querysat}
on unfiltered random 3-SAT at the satisfiability threshold and satisfiable $k$-SAT instances with 100 to 1{,}000 variables.
For reference, we also include NeuroSAT~\citep{selsam2019neurosat} for $k$-SAT.

We test generalization in problem size: every model is trained on instances of at most 100 variables
and tested on instances of up to 1{,}000 variables, with a step budget proportional to the instance size.
CAssata uses 162 steps per stage. A step is one iteration of the respective model.
Matching these counts does not equate computation or elapsed time.

\begin{figure}[!ht]
  \centering
  \includegraphics[width=0.49\linewidth]{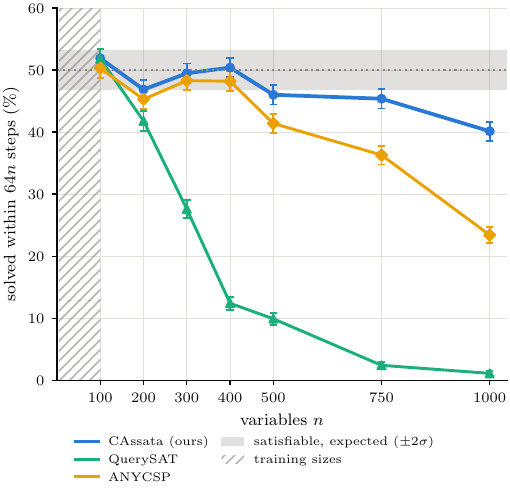}\hfill
  \includegraphics[width=0.49\linewidth]{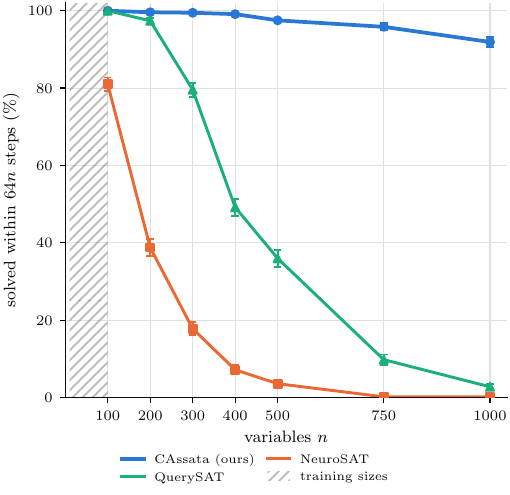}
\caption{Scaling beyond training sizes on random 3-SAT (left) and satisfiable $k$-SAT (right). 1{,}000 instances per size for 3-SAT and 500 instances for satisfiable $k$-SAT.
The step budget is proportional to the number of variables $n$, with $64n$ rollout steps per instance.
CAssata uses training seed 0 averaged over five rollout seeds. Baselines use one run per instance.
For a solved fraction $p$ on $N_{\mathrm{test}}$ instances, bars show the binomial reference scale $\sqrt{p(1-p)/N_{\mathrm{test}}}$.
They do not measure training variability or account for repeated rollouts.}
  \label{fig:scaling}
\end{figure}

The random 3-SAT instances are generated at threshold as described in~\cref{sec:setup-problems}.
We keep unsatisfiable formulas in the denominator. Filtering by success within a timeout
would preferentially retain easy instances. The band in \cref{fig:scaling} shows two standard deviations
around 50\% under a binomial model with 1{,}000 draws and satisfiability probability $1/2$.
The actual number of satisfiable test instances is unknown.
The observed fraction solved is a lower bound on the satisfiable fraction.

At 400 variables CAssata solves 50.4\% of all 3-SAT formulas and ANYCSP solves 48.2\%.
At 1{,}000 variables the corresponding fractions are 40.1\% and 23.4\%, and QuerySAT solves 1.1\%.
CAssata and QuerySAT trained on satisfiable formulas with 5--100 variables,
ANYCSP on its native distribution with 100 variables.

On satisfiable $k$-SAT at 1{,}000 variables, the checkpoint used in the timing experiment
solves 91.9\% within $64n$ steps, compared with 2.8\% for QuerySAT and 0.2\% for NeuroSAT.
This checkpoint has the highest solve rate of our five training runs at that size.
Their mean is 85.9\% and their range is 74.6--91.9\% (\cref{tab:training-seeds}).
From 500 variables up, even the lowest scoring run on each family exceeds the corresponding baselines.

The models also differ in when they solve, as the solve rate over the steps of a rollout shows (\cref{sec:appendix-rollout-steps}).
QuerySAT solves almost all instances it ever solves within the first few steps per variable:
on 3-SAT with 500 variables, it solves 9.5\% of the instances within 1{,}000 steps and 9.9\% within 32{,}000 steps.
CAssata and ANYCSP keep solving late in their rollouts, CAssata from 22\% within 1{,}000 steps to 46\% within 32{,}000 steps
and ANYCSP from 17\% to 41\%, both still find new solutions at the end of the budget.
Notably, larger instances need longer rollouts: the median number of steps until CAssata solves a $k$-SAT instance
grows from 44 at 100 variables to about 3{,}200 at 1{,}000 variables.

\subsection{When Does Self-Reduction Help at Inference?}
\label{sec:srs-test}
We compare two ways of continuing the same search. For each task we fix one checkpoint trained with SRS.
For each instance and seed, both runs follow the same first 162 updates.
One continues on the full formula. The other alternates restrictions and undos with 162 steps per stage,
charging both branches to the budget. We check for solutions every two steps in this experiment.

\begin{table}[!ht]
  \centering
  \small
  \begin{tabular}{llrrr}
    \toprule
    Task & Rollout & Median steps & Unsolved at 4{,}050 & Unsolved at 100{,}000 \\
    \midrule
    $k$-SAT & Plain & 540 & 662 & 50 \\
    \rowours & SRS & 646 & 750 & 31 \\
    Sudoku & Plain & 2{,}024 & 1{,}597 & 84 \\
    \rowours & SRS & 2{,}174 & 1{,}660 & 12 \\
    \bottomrule
  \end{tabular}
  \caption{\textbf{Paired inference runs.} Each row counts 5{,}000 runs, ten seeds on each of
  500 instances. We use $k$-SAT with 500 variables and the 500 highest-rated puzzles in the
  Sudoku-Extreme test split, including the top 100 used for validation. The intermediate budget is 25 stage lengths.}
  \label{tab:srs}
\end{table}

On both tasks, plain search takes fewer steps at the median and still leaves fewer
runs unsolved after 4{,}050 steps (\cref{tab:srs}).
At 100{,}000 steps, SRS leaves fewer runs unsolved on both tasks.
The gain in solve rate is 1.44 percentage points on Sudoku (95\% paired bootstrap interval
$[0.76,2.20]$) and 0.38 points on $k$-SAT, where the interval reaches zero ($[0.00,0.88]$).
We resample 500 instances with replacement 2{,}000 times, keeping all ten pairs of runs per instance,
and report percentile intervals. These intervals describe variation across the selected instances
at fixed weights. The comparison isolates the inference procedure, including state reinitialization.
It cannot tell us whether training with SRS improves the learned rule.

\subsection{Sudoku, 3-Coloring and Integer Factorization}
\label{sec:experiments-structured}

In this section, we report performance on more-structured SAT problems, such as Sudoku, 
3-coloring and integer factorization. In contrast to random SAT, their
structure has to be encoded into a CNF first, giving it more regularities
than random 3-SAT and $k$-SAT.
\Cref{sec:appendix-other-timings} gives solve times of CAssata and classical solvers on 3-coloring and Sudoku.

\paragraph{Sudoku-Extreme.}
We sample 1{,}000 distinct training puzzles, 167 for each rating 1--4 and 166 for each rating 5--6.
Following \citet{wang2025hrm}, we keep each original and generate 1{,}000 variants per puzzle
by permuting digits, rows and columns within bands and stacks, permuting bands and stacks, and transposing grids.
We use the puzzle rules in the CNF and train without the supplied solutions.
Unit propagation alone solves 47{,}289 of the 422{,}786 puzzles in the Sudoku-Extreme test split,
all of rating 0 or 1.
CAssata solves 99.957\% of the remaining 375{,}497 puzzles within 65{,}536 steps.
With a limit of 524{,}288 steps, the median first solution occurs at step 680 and the last at step 182{,}354
(\cref{fig:sudoku-solve-rate}). Thus every recorded solution falls within 200{,}000 steps.
\Cref{tab:other-timings} reports wall times on a separate sample.

\begin{table}[!ht]
  \centering
  \small
\begin{minipage}[t]{0.47\linewidth}
\centering
\begin{tabular}{lrr}
\toprule
Model & Parameters & Solved (\%) \\
\midrule
HRM~\citep{wang2025hrm} & 27M & 55.0 \\
\rowstripe TRM~\citep{jolicoeurmartineau2025less} & 5M & 87.4 \\
EqR~\citep{huang2026equilibrium} & 5M & 93.0 \\
\rowstripe FPRM~\citep{movahedi2026fixed} & 7M & 94.2 \\
Reasoning NCA~\citep{etcheverry2026reasoning} & 603K & 75.6 \\
\rowstripe EBR~\citep{chen2026energy} & 1.8M & 99.4 \\
CRAM~\citep{hoover2026classical} & \textbf{7.7K} & 99.996 \\
\rowours CAssata & 30K & 100.0 \\
\bottomrule
\end{tabular}
\caption{\textbf{Sudoku-Extreme}. Published results with 1{,}000 training puzzles and our result including unit propagation.
Methods differ in inputs and search budgets. CRAM uses four chains and counts nonzero weights (263K trainable).
We report the solve rate of single rollouts, one per residual puzzle.}
\label{tab:sudoku}
\end{minipage}\hfill
\begin{minipage}[t]{0.51\linewidth}
\centering
\begin{tabular}{lrrrr}
\toprule
Set & Vertices & Edges & Solved (\%) & Median steps \\
\midrule
SATLIB & 30 & 60 & 100.0 & 44 \\
 \rowstripe & 50 & 115 & 100.0 & 56 \\
 & 75 & 180 & 100.0 & 92 \\
 \rowstripe & 100 & 239 & 100.0 & 160 \\
 & 125 & 301 & 100.0 & 204 \\
 \rowstripe & 150 & 360 & 100.0 & 360 \\
 & 175 & 417 & 100.0 & 600 \\
 \rowstripe & 200 & 479 & 100.0 & 1{,}060 \\
\midrule
Threshold & 300 & 703 & 94.0 & 3{,}684 \\
 \rowstripe & 400 & 937 & 81.4 & 12{,}836 \\
\bottomrule
\end{tabular}
\caption{\textbf{3-coloring.} Share of runs solved within 65{,}536 steps and first step by which half are solved.
We run once per SATLIB graph and five times per threshold validation graph.
Each set has 100 graphs per size, except 999 at 50 and 101 at 150 vertices.}
\label{tab:3color}
\end{minipage}
\end{table}

CAssata receives the Sudoku constraints explicitly and checks candidate solutions against them.
Its result measures search with known rules. Comparisons to systems that infer rules from examples
confound representation, supervision and inference budget.
For example, the cells of Reasoning NCA~\citep{etcheverry2026reasoning} see only their $3\times3$
neighborhood and have to learn the Sudoku rules from solved puzzles,
using attention weights that depend on the position in the grid.
CAssata receives the rules as edges of the unit-propagated occurrence graph and requires
no positional encoding.
However, the graph is highly connected: in 100 test puzzles spread over all ratings,
the two cells furthest apart are only 10--14 hops from each other (see \cref{tab:diameter} for the graph diameter of all problem families).

\paragraph{3-Coloring.}
In a pilot run with literal flips, the student solved 100\% of the repaired training inputs
at each of the 19 checks from step 50 to 950, yet solved 0\% of the original validation graphs at every check.
A pilot run with rewiring reached 99.6\% on validation at step 950.
These are single runs at training sizes. They illustrate the failure mode of literal repair
in \cref{sec:unsupervised-training}. We use graph repair and match color permutations
within each connected component for the results below.
The initial training graphs were connected. On the 200-vertex SATLIB set a model trained on those graphs
solved 38 of 100 instances, all among the 41 graphs without an isolated vertex.
This observation motivated us to add one isolated vertex to every training graph.
The selected model, trained for 5{,}000 steps without SRS, solves all SATLIB instances
within 65{,}536 steps of one rollout (\cref{tab:3color}).
\Cref{sec:appendix-other-timings} compares its solve times with classical solvers on threshold graphs with 400 and 600 vertices.
Coloring has a special symmetry: given any proper coloring, we can permute its colors
to satisfy either value of any single vertex--color variable. Both restrictions are therefore satisfiable.
The 3-coloring instances have the highest diameters in the CNF occurrence graph CAssata operates on.
The median graph diameter is 19 hops for the 400-vertex graphs, compared to 13 for the 40-vertex training instances (see
\cref{tab:diameter} for the full comparison).

\paragraph{Comparison with supervised training on 3-coloring.}
How well does hindsight planting fare against a solver trained with access to solutions?
A fixed target can penalize even a correct prediction. Cycling the three colors, for example,
changes the label of every vertex while preserving a valid coloring.
We therefore train a second set of CAssata models with a solution oracle that favors
colorings close to the model's prediction (\cref{sec:supervised}).
On fresh threshold graphs with 300 vertices, the two methods are close:
hindsight planting solves 92.5\% and supervision 93.4\%, averaged over five training seeds.
At 400 vertices, hindsight planting performs better, with 83.0\% against 74.6\%.
Its five runs lie within 82.6--84.0\%, while the supervised runs range from 62.6\% to 84.8\%
(\cref{tab:color-supervision}).

\begin{wrapfigure}{r}{0.45\linewidth}
  \centering
  \includegraphics[width=\linewidth]{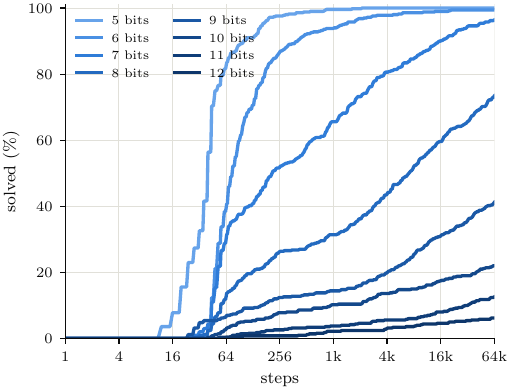}
\caption{Factorization of the product of two $b$-bit primes: share of instances solved over the steps of one rollout, 500 instances per bit size.}
  \label{fig:factor}
\end{wrapfigure}

\paragraph{Integer Factorization.}
This task illustrates a limitation of local search on circuit encodings~\citep{mosca2022factoring}. In our comparison
on products of two 12-bit primes, on one core of a Ryzen 7 7840HS, YalSAT solves only 28 of 100 instances within a 60\,s timeout per instance,
while Glucose 4.2.1 solves every instance within 40\,ms (17\,ms at the median), process start-up included.
CAssata also performs poorly (\cref{fig:factor}), already inside its training range of 6--10 bits:
within 65{,}536 steps, it solves 99.4\% of the 6-bit instances, but only 73\% at 8 bits and 22\% at 10 bits,
and beyond the training range it solves 13\% at 11 bits and 6\% at 12 bits.

One possible obstacle is coordination across gates.
In a Tseitin-encoded array multiplier, the inputs determine the intermediate sums and carries.
Changing one input bit can require many gate outputs to change together.
Such dependencies can hinder local search~\citep{pham2007building,jarvisalo2008justification}.
A second obstacle is transfer from the repaired formulas.
The reported model flips literal signs, which can change the gate constraints themselves.
We also explored replacing the product by the product of the teacher's proposed factors.
That preserves multiplication but can change many product bits, and the proposed factors need not be prime.
The present experiments do not distinguish these explanations.

\WFclear

\section{Discussion and Limitations}
\label{sec:limitations}
Local search heuristics such as probSAT and YalSAT change one variable at a time.
A parallel rule faces a coordination problem. Two updates that would each repair a clause in isolation
can together break another clause.
Yet on $k$-SAT, a learned rule that updates half of all occurrences in expectation
finds solutions on instances ten times the largest training size.
On the workstation, six parallel GPU rollouts reach a median of 0.12\,s versus 0.39\,s
for six CPU cores running YalSAT. On 64 server cores YalSAT reaches 0.08\,s
(\cref{tab:sr1000-solvers}). The ranking depends on the hardware and the problem family.

We also have evidence that CAssata can beat CDCL where classical local search is weaker:
on 3-coloring with 600 vertices, a single rollout solves more instances within 10 seconds
than Kissat and Glucose on one core, while YalSAT solves the fewest.
With 6 parallel rollouts, CAssata also has the lowest median solve time among the parallel solvers
on 6 cores, although Painless and MallobSat solve more instances (\cref{sec:appendix-other-timings}).
On smaller graphs with 400 vertices, however, Kissat and Glucose solve more instances in one rollout
than CAssata,
and on Sudoku both CDCL solvers we timed have lower medians than our model (\cref{tab:other-timings}).
These times exclude training (\cref{app:training}).

\paragraph{What does the rule learn?}
The median step count on $k$-SAT rises from 44 at 100 variables to about 3{,}200 at 1{,}000.
Solutions continue to appear well beyond the longest gradient path in training.
This is compatible with repeated stochastic exploration guided by a short-term heuristic.
Resetting hidden state disrupts search near a solution (\cref{sec:interventions}),
but these interventions do not measure how long the model retains useful information.
The inference procedure also matters. On the hardest-rated Sudoku sample SRS leaves
12 of 5{,}000 runs unsolved at 100{,}000 steps, compared with 84 for plain search.
Separating the effect of training on restrictions from that of spending more updates per training example
would require a training comparison at matched compute.

\paragraph{When do targets transfer?}
A student could learn to solve repaired formulas while making no progress on the inputs.
On $k$-SAT, the fraction of the batch requiring repair falls from 95.8\% in the first
100 steps to 1.5\% in the last 100. Even at the end, that fraction is 30.7\% on Sudoku
and 81.3\% on integer factorization (\cref{fig:training-targets}).
These fractions reflect which problems remain in the pool as well as the teacher's ability.
A repair that breaks the original encoding can work for Sudoku and fail for coloring.
In particular, a solver can avoid every edge conflict by leaving vertices uncolored.
Repairing the graph and matching equivalent colorings addresses that failure in our experiments.

\paragraph{Scope.}
CAssata searches for witnesses and cannot prove unsatisfiability.
We train separate models for each family and observe substantial variation between training runs
at large sizes (\cref{tab:training-seeds}). Our experiments do not establish that learning
a family is computationally easier than solving one instance.
Access to a family lets us reuse failed attempts across instances.
The coloring experiments show why the choice of repair matters.
An assignment that fails on one formula can supervise search on another and on its restrictions,
but the repaired problem must still reward behavior useful on the original task.

\section*{Disclosure of AI use}
We used large language models to assist with software development, experimentation,
literature review, and the drafting and revision of this manuscript.
The authors take full responsibility for the contents of this paper.

\bibliographystyle{unsrtnat}
\bibliography{references}

\appendix
\section{Model and Training}
\label{sec:appendix}

\subsection{Architecture and Training Configuration}
All models share the architecture in \cref{tab:architecture} and the training settings in \cref{tab:training-config}.
\begin{table}[!htb]
  \centering
  \begin{tabular}{lll}
    \toprule
    Component & Choice & Value \\
    \midrule
    State & channels $C$ (channel 0: belief logit) & 16 \\
    \rowstripe & sphere radius (largest belief logit) & 5 \\
    Perception & attention heads per edge type & 2 \\
    \rowstripe & value width $d$ per head & 12 \\
    Update & MLP widths (one ReLU hidden layer) & $95 \to 256 \to 16$ \\
    \rowstripe & fire rate of the update mask & 0.5 \\
    \midrule
    Parameters & & 30{,}482 \\
    \bottomrule
  \end{tabular}
  \caption{\textbf{Architecture} of all models.}
  \label{tab:architecture}
\end{table}

\begin{table}[!htb]
  \centering
  \small
  \begin{tabular}{ll}
    \toprule
    Setting & Value \\
    \midrule
    Optimizer & Adam ($\beta_1 = 0.9$, $\beta_2 = 0.999$) \\
    \rowstripe Learning rate & $10^{-3}$, divided by 3 at steps 3{,}000 and 6{,}000 (integer factorization: 4{,}000, 8{,}000) \\
    Gradient clipping & norm 1.0 \\
    \rowstripe Batch size & 512 \\
    Checkpoint weights & EMA, decay 0.99 \\
    \rowstripe Pool & 1{,}024 slots, refresh 1/16 of each batch (Sudoku, integer factorization: 1/8) \\
    Target logit $\tau$ & 4.5 \\
    \rowstripe Precision & bfloat16 update MLP, fp32 otherwise \\
    Seed & 0 \\
    \midrule
    \multicolumn{2}{l}{\textit{Hindsight planting}} \\
    Student rollout $T$ & 48--54 steps per stage (3-coloring: 64--72 steps, no SRS) \\
    \rowstripe Teacher weights & EMA of the student, decay 0.95 \\
    Teacher rollout & $\kappa T$ steps per stage, $\kappa = 3$ (integer factorization, 3-coloring: 2) \\
    \midrule
    \multicolumn{2}{l}{\textit{Hindsight planting on 3-coloring}} \\
    Planting & same-color edges moved in the graph (\cref{sec:unsupervised-training}) \\
    \rowstripe Target & color permutation with the lowest loss, per connected component \\
    Training graphs & one isolated vertex added to each \\
    \bottomrule
  \end{tabular}
  \caption{\textbf{Training configuration} of all models, unless noted.}
  \label{tab:training-config}
\end{table}

\subsection{Branch Selection and State Transfer in CAssata}
\label{sec:srs-cassata}

\paragraph{Choosing a restriction.}
The teacher and student sample variables independently (\cref{fig:unsupervised-self-reduction}).
The current formula $G$ is $F$ for the teacher and at inference, and $F'$ for the student.
After a stage on $G$, we draw $x$ uniformly from the variables that occur in $G$ but in no unit clause.
If there are no such variables, we draw uniformly from all variables.
We form the two restrictions $G|_{x=v}$ for $v\in\{0,1\}$.
An empty clause rules out that branch. If no clauses remain, the fixed bit already solves $G$
with any values for the other variables. Neither case requires a network update.

\paragraph{Carrying state across formulas.}
Each branch we explore runs for one stage, starting with the states of the surviving occurrences.
When both branches are available, a fair coin selects the one whose state we carry back to $G$.
We keep its surviving states and reinitialize all removed cells, including those in clauses
satisfied by the fixed bit. We then run another stage on $G$ (the \emph{undo}).
Each new restriction starts from the full formula. At inference a solution on either branch
ends the search once we restore the fixed bit and verify the assignment on $F$.
\Cref{sec:setup-inference} gives the step budgets and the single-branch variant used for timing.

\paragraph{Learning from a branch without a target.}
We supervise the student directly on the branch $x=y_x$.
The remaining bits of $y$ may fail on the other branch, so we apply no direct loss there.
If the coin selects this branch, the loss after the undo backpropagates through its surviving cells.
Otherwise we skip its computation.
In \cref{fig:unsupervised-self-reduction}, the student trains towards $(1,1)$ on the branch
$x_3=0$ and receives a gradient through $x_3=1$ when it resumes search on $F'$.

We sum the per-occurrence BCE terms in \cref{eq:loss} at the parent, agreeing branch and undo endpoints
and divide by the number of occurrences scored at these endpoints.
The longest gradient path spans $3T$ updates, even when we compute both branches.

\subsection{The Training Pool and Graph Repair}
\label{sec:pool-repair}

\paragraph{Replacing instances.}
We sample 512 distinct slots uniformly from the 1{,}024 slots in the pool.
We refill all slots retired at the previous step. We also refresh a uniformly chosen subset
of the batch, which can overlap with the refilled slots (\cref{tab:training-config}).
We retire a slot when the student solves the original instance, even if its solution differs
from the target. Solving a repaired instance alone does not retire the slot.

\paragraph{Reusing states.}
For hindsight planting we cache the last state and, when available, the teacher's solution
under a hash of the original formula's literal sequence and clause lengths.
The cache holds up to 4{,}096 entries and evicts the least recently used first.
Thus a formula drawn again after replacement can recover its state and skip the teacher
if its solution is still cached. On a cache miss the teacher starts from a fresh state.

\paragraph{Decoding a coloring.}
We keep the color of every vertex with exactly one positive color bit in the teacher's readout.
We then process vertices with several positive bits in random order, followed by those with none,
also in random order. The former choose among their positive bits and the latter among all three colors.
Each vertex takes the eligible color used by the fewest already colored neighbors, breaking ties uniformly.

\paragraph{Rewiring edges.}
We remove all monochromatic edges. For each removed edge we choose one of its endpoints
and a vertex of the same graph independently and uniformly, and propose joining them.
We accept only new edges between different colors, keeping the first of any duplicate proposals.
We resample both choices for each rejected proposal, for up to 20 parallel rounds in total.
For each edge still pending, we then enumerate all valid replacements at either endpoint,
choose one uniformly, and drop the edge only if none exists.
The implementation caps degrees at 56, which cannot bind on our training graphs of at most 41 vertices.
We compute connected components for color matching on the graph the student receives,
including any isolated vertices.

\subsection{Training Cost}
The main checkpoints use one NVIDIA A100 each except for 3-coloring, which uses an H200.
The additional training runs in \cref{tab:training-seeds} use H200s.
We also measure the first training steps on the RTX 4060 Laptop GPU we use for inference.

For Sudoku, we extended training after 12{,}000 optimizer steps. Across four rollout seeds,
the model solved 98--100 of the 100 highest-rated validation puzzles and 498--499 of the
500 sampled uniformly within 131{,}072 search steps per puzzle.
We reset the optimizer and training pool and trained for another 8{,}000 steps at the final
learning rate of the schedule, $1.1\times10^{-4}$, selecting the checkpoint 1{,}000 steps into this run.
\begin{table}[!htb]
  \centering
  \small
  \begin{tabular}{llrrrr}
    \toprule
     & & & A100 & \multicolumn{2}{c}{RTX 4060 Laptop} \\
    \cmidrule(lr){4-4}\cmidrule(lr){5-6}
    Family & Rollout & Steps & time (h) & time (h) & memory (GB) \\
    \midrule
    $k$-SAT & SRS & 10{,}000 & 3.9 & 12.5$^\ast$ & 6.2 \\
    \rowstripe 3-SAT & SRS & 10{,}000 & 2.8 & 7.0$^\ast$ & 3.7 \\
    3-coloring & Plain & 5{,}000 & 24\,min$^\ast$ & 50\,min$^\ast$ & 1.5 \\
    \rowstripe Sudoku & SRS & 13{,}000 & 13.6 & -- & -- \\
    Integer factorization & SRS & 16{,}000 & 14.5 & -- & -- \\
    \bottomrule
  \end{tabular}
  \caption{\textbf{Training cost} with hindsight planting at batch size 512. A100 (80\,GB): wall time up to the selected checkpoint. Laptop (8\,GB): peak memory, and time extrapolated from steps 11--60 ($^\ast$), which on the A100 is within 20\% of the whole run. Sudoku and integer factorization do not fit into the laptop's memory. The 3-coloring model was trained on an H200, and its A100 time is extrapolated in the same way.}
  \label{app:training}
\end{table}

\subsection{Training Curves of Hindsight Planting}
\begin{figure}[!htb]
  \centering
  \includegraphics[width=0.9\linewidth]{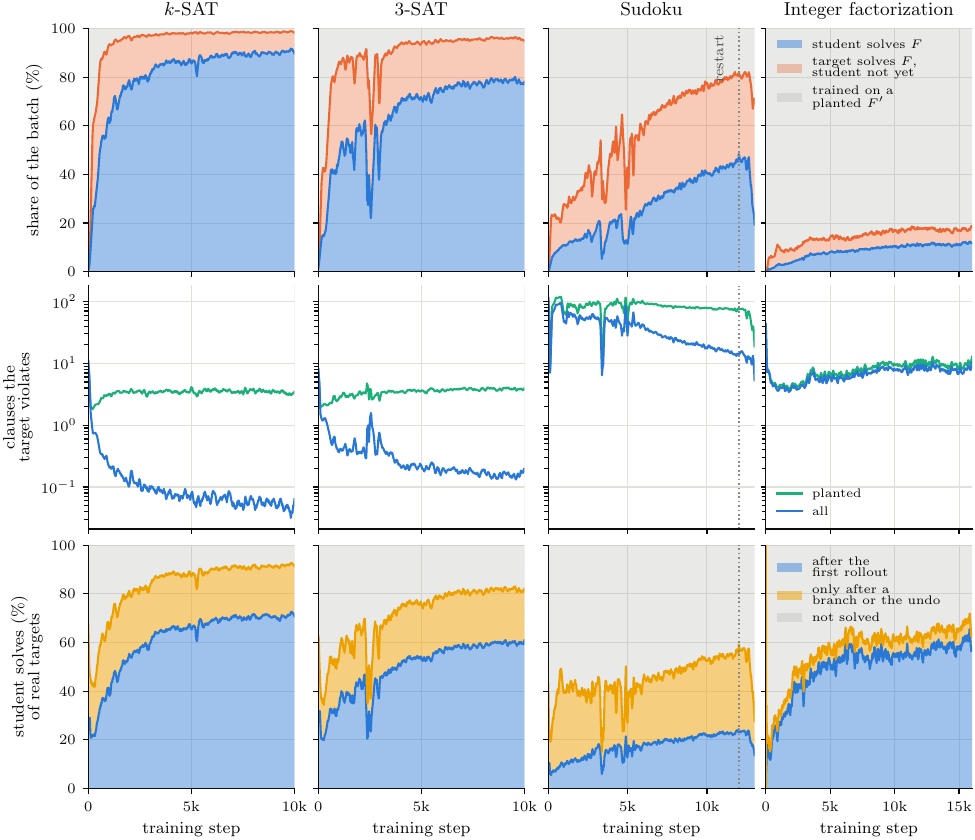}
  \caption{\textbf{Hindsight planting during training.} Curves show 100-step averages.
    The top row splits each batch by whether the student solves $F$, only the target satisfies $F$,
    or the student trains on a planted $F'$.
    The middle row shows the mean number of clauses the target violates in $F$,
    averaged over planted instances alone and over the full batch.
    For targets that satisfy $F$, the bottom row shows when the student first solves $F$, if at all.
    We reset the optimizer and pool at step 12{,}000 on Sudoku.}
  \label{fig:training-targets}
\end{figure}

On random SAT and Sudoku, the student gradually trains on more of the original formulas
as fewer instances require planting (\cref{fig:training-targets}).
On $k$-SAT, the share of planted instances falls from over 90\% to 1.5\%.
On integer factorization, the share averages 81.3\% over the last 100 steps.
On random SAT, the mean number of violated clauses per instance falls mainly because
the teacher solves more formulas outright. After about thousand training steps,
the remaining failed attempts still violate roughly three to four clauses on average.

Some student rollouts first solve at a branch endpoint or after the undo.
These training curves have no matched plain-rollout control.
\Cref{sec:srs-test} compares the two procedures at inference with fixed weights.
We note that pool dynamics are not isolated in \cref{fig:training-targets}.
Solving easy instances quickly and hard ones slowly, shifts the pool composition
towards harder instances, changing our training statistics which are based on the batch,
sampled from the pool.
We therefore omit loss curves, as they are particularly sensitive to the pool dynamics.

\FloatBarrier
\subsection{Graph Diameter}
We report distances in the occurrence graph to describe the connectivity of the encodings.
One update can span up to three edges via variable votes, clause features and attention
(\cref{sec:architecture}). On a fixed graph, a dependency across $D_g$ edges therefore requires
at least $\lceil D_g/3\rceil$ updates. This bound concerns the learned rule alone and excludes
the global solve check and changes of graph during SRS.
\begin{table}[!htb]
  \centering
  \begin{tabular}{lllrrrr}
    \toprule
     & & & & \multicolumn{3}{c}{Diameter (hops)} \\
    \cmidrule(lr){5-7}
    Family & Split & Size & Cells & min & median & max \\
    \midrule
    $k$-SAT & train & $n = 100$ & 2{,}312 & 5 & 5 & 5 \\
     \rowstripe & test & $n = 1{,}000$ & 22{,}633 & 6 & 6 & 7 \\
    3-SAT & train & $n = 100$ & 1{,}284 & 6 & 6 & 7 \\
     \rowstripe & test & $n = 1{,}000$ & 12{,}774 & 8 & 8 & 8 \\
    3-coloring & train & $|\mathcal{V}| = 40$ & 948 & 11 & 13 & 19 \\
     \rowstripe & test & $|\mathcal{V}| = 400$ & 9{,}222 & 17 & 19 & 23 \\
    Sudoku & train & ratings 1--6 & 2{,}777 & 10 & 11 & 15 \\
     \rowstripe & test & all ratings & 3{,}487 & 10 & 11 & 14 \\
    Integer factorization & train & $b = 10$ & 4{,}415 & 11 & 11 & 11 \\
     \rowstripe & test & $b = 12$ & 6{,}681 & 11 & 11 & 11 \\
    \bottomrule
  \end{tabular}
  \caption{\textbf{Graph diameter}: hops between the two cells furthest apart, at the largest training and test size, with cells as neighbors if they share a clause or a variable. Min, median and max over 100 instances per row; cells: median count. Sudoku: 100 puzzles of the training set, and 100 test puzzles evenly spaced in rating. Sudoku and integer factorization instances are after unit propagation. The 3-coloring training graphs are generated connected (measured before the isolated vertex is added), but 97 of the 100 test graphs are not, so we measure their largest component.}
  \label{tab:diameter}
\end{table}

\section{Baselines}
\label{sec:appendix-baselines}
As we had to retrain all neural baselines ourselves (\cref{sec:setup-baselines}), we check them on the test protocols of their papers.
At 32 rounds our retrained QuerySAT solves 84.51\% versus the published 72.12\%.
The difference narrows to 0.46 percentage points at 4{,}096 rounds.
The training ranges and budgets differ as detailed in \cref{sec:setup-baselines}.

\begin{table}[H]
  \centering
  \small
  \begin{tabular}{lllrr}
    \toprule
    Model (trained on: reported / ours) & Test set & Budget & Reported (\%) & Ours (\%) \\
    \midrule
    NeuroSAT & $k$-SAT(40) & 26 rounds & 70 & 66{\scriptsize\,$\pm$\,1.1} \\
    \rowstripe \quad ($k$-SAT(10--40) / $k$-SAT(10--100)) & $k$-SAT(200) & 26 rounds & ${<}10$ & 5.4{\scriptsize\,$\pm$\,1.0} \\
     & $k$-SAT(200) & 104 rounds & 25 & 22.2{\scriptsize\,$\pm$\,1.9} \\
    \midrule
    QuerySAT & $k$-SAT(3--200) & 32 rounds & 72.12 & 84.51{\scriptsize\,$\pm$\,0.36} \\
    \rowstripe \quad ($k$-SAT(3--100) / $k$-SAT(10--100)) & $k$-SAT(3--200) & 512 rounds & 96.61 & 98.41{\scriptsize\,$\pm$\,0.13} \\
     & $k$-SAT(3--200) & 4{,}096 rounds & 99.05 & 99.51{\scriptsize\,$\pm$\,0.07} \\
    \midrule
    ANYCSP & SATLIB uf50, uf100, uf150 & $10 \times 10{,}000$ steps & 100 & 100 \\
    \rowstripe \quad (3-SAT(100) / 3-SAT(100)) & SATLIB uf200 & $10 \times 10{,}000$ steps & 97{\scriptsize\,$\pm$\,1.7} & 98{\scriptsize\,$\pm$\,1.4} \\
     & SATLIB uf250 & $10 \times 10{,}000$ steps & 99{\scriptsize\,$\pm$\,1.0} & 99{\scriptsize\,$\pm$\,1.0} \\
    \bottomrule
  \end{tabular}
  \caption{\textbf{Retrained baselines} on the protocols of their papers~\citep{selsam2019neurosat,ozolins2022querysat,tonshoff2023anycsp}, one training run each. Numbers in brackets after a family: variables per instance. $\pm$: binomial standard error over the test instances (NeuroSAT: 2{,}000 at $k$-SAT(40), 500 at $k$-SAT(200); QuerySAT: 10{,}000; SATLIB: 100 per set). We give no error for the reported values of NeuroSAT (test set size not stated) and QuerySAT (error is over training runs).}
  \label{app:baselines}
\end{table}

\section{Additional Results}
\label{sec:appendix-results}

\subsection{Training Seeds}
\label{sec:training-seeds}
To check how much our results depend on the training run, we train the 3-SAT and $k$-SAT models from five seeds
and evaluate them on the scaling benchmarks of \cref{sec:experiments-scaling}.
The spread is larger at 1{,}000 variables than at 100 on both families.
On 3-SAT at 1{,}000 variables, seed 0 lies within the range of the other four. Seed 1 is the best at every size from 200 variables up (43.5\% against 40.1\% at 1{,}000 variables).
On $k$-SAT, seed 0 is the best at 1{,}000 variables (91.9\% against 91.3\% for seed 4), and seed 4 leads at 200, 300, 500 and 750 variables.
Training is not deterministic even for a fixed seed: our CUDA kernels sum the gradients with atomic additions,
whose order varies between runs, and floating-point addition is not associative.
Seed 0 denotes the original checkpoint for each task. We retrain seeds 1--4 with ten data workers.
The original 3-SAT run used 30 workers. The spread therefore describes run-to-run variability
and does not isolate the random seed.

\begin{table}[!htb]
  \centering
  \small
  \begin{tabular}{lrrrrrrrrr}
    \toprule
     & & \multicolumn{5}{c}{Training seed} & & & \\
    \cmidrule(lr){3-7}
    Family & $n$ & 0 & 1 & 2 & 3 & 4 & Mean & Std.\ dev. & Binomial SE \\
    \midrule
    3-SAT & 100 & 51.9 & 52.0 & 51.8 & \textbf{52.2} & 52.0 & 52.0 & 0.1 & 1.6 \\
     \rowstripe & 200 & 46.9 & \textbf{47.3} & 46.5 & 46.9 & 46.4 & 46.8 & 0.3 & 1.6 \\
     & 300 & 49.5 & \textbf{50.1} & 48.6 & 49.1 & 48.6 & 49.2 & 0.6 & 1.6 \\
     \rowstripe & 400 & 50.4 & \textbf{51.6} & 49.1 & 49.7 & 48.9 & 49.9 & 1.1 & 1.6 \\
     & 500 & 46.0 & \textbf{47.3} & 44.3 & 45.5 & 43.2 & 45.3 & 1.6 & 1.6 \\
     \rowstripe & 750 & 45.4 & \textbf{48.2} & 42.4 & 42.9 & 40.2 & 43.8 & 3.1 & 1.6 \\
     & 1{,}000 & 40.1 & \textbf{43.5} & 35.7 & 35.6 & 31.1 & 37.2 & 4.8 & 1.5 \\
    \midrule
    Satisfiable $k$-SAT & 100 & \textbf{100.0} & 99.9 & 99.9 & \textbf{100.0} & \textbf{100.0} & 100.0 & 0.0 & 0.1 \\
     \rowstripe & 200 & 99.6 & 98.7 & 99.4 & 99.5 & \textbf{99.8} & 99.4 & 0.4 & 0.3 \\
     & 300 & 99.5 & 99.0 & 99.2 & 99.4 & \textbf{99.7} & 99.3 & 0.3 & 0.4 \\
     \rowstripe & 400 & \textbf{99.1} & 97.6 & 98.4 & 98.5 & \textbf{99.1} & 98.5 & 0.6 & 0.5 \\
     & 500 & 97.5 & 95.2 & 96.9 & 97.5 & \textbf{98.3} & 97.1 & 1.1 & 0.8 \\
     \rowstripe & 750 & 95.8 & 87.8 & 93.4 & 94.2 & \textbf{96.2} & 93.5 & 3.4 & 1.1 \\
     & 1{,}000 & \textbf{91.9} & 74.6 & 85.9 & 86.0 & 91.3 & 85.9 & 6.9 & 1.6 \\
    \bottomrule
  \end{tabular}
  \caption{\textbf{Training seeds}: solve rate (\%) within $64n$ steps of CAssata trained from five seeds, on the instances of \cref{fig:scaling}: 1{,}000 per size for 3-SAT and 500 for satisfiable $k$-SAT. Seed 0 is the model used in the rest of the paper. Every entry is a mean over five rollout seeds, with sample standard deviations below 1.9 percentage points. Std.\ dev.: sample standard deviation over the five training seeds, in percentage points. Binomial SE gives the single-run reference scale at the mean solve rate, in percentage points.}
  \label{tab:training-seeds}
\end{table}

\paragraph{3-coloring.}
We compared the model in \cref{tab:3color} with a model trained for 10{,}000 steps
with SRS and evaluated with SRS. In one rollout per graph, the latter solved 89 of
the 100 SATLIB graphs at 200 vertices and 72 and 53 of the 100 threshold graphs
at 300 and 400 vertices, respectively. We retained the model without SRS.
Training duration and the use of SRS during both training and search changed together,
so this comparison cannot isolate the effect of SRS.

How representative is the selected checkpoint? We repeated its training procedure five times
(seeds 0--4) and ran each checkpoint five times on each of the same validation graphs.
At 300 vertices the five retrainings averaged 91.0\% solved (range 89.4--92.6\%),
and at 400 vertices they averaged 74.6\% (71.8--78.6\%).
The selected checkpoint exceeded all five retrainings at both sizes (94.0\% and 81.4\%).

\subsection{Hindsight Planting and Closest-Target Supervision on 3-Coloring}
\label{sec:supervised}
Hindsight planting decodes the teacher's prediction into a coloring and repairs the graph to make that coloring valid
(\cref{sec:unsupervised-training}). With access to a solution oracle, we can instead keep
the graph fixed and ask for a valid coloring close to the student's prediction.
In particular, if the student already produces a valid coloring, there is no reason to ask it
to reproduce a different one.

\begin{figure}[H]
  \centering
  \resizebox{0.66\linewidth}{!}{\begin{tikzpicture}[
  font=\sffamily\footnotesize,
  >={Latex[length=4.5pt,width=4pt]},
  flow/.style={->, line width=0.7pt},
  part/.style={draw=none, rounded corners=4pt},
  cardframe/.style={draw=black!40, line width=0.5pt, rounded corners=2.5pt, fill=white},
  lbl/.style={font=\sffamily\scriptsize, align=center, inner sep=1.5pt},
  note/.style={font=\sffamily\scriptsize, text=black!60, align=center, inner sep=1.5pt},
  head/.style={font=\sffamily\small, inner sep=1.5pt},
  bit/.style={draw=black!80, line width=0.45pt, minimum size=0.34cm, inner sep=0pt, font=\scriptsize},
  tgcl/.style={draw=ccl!60, line width=0.55pt},
  tgli/.style={draw=cli!60, line width=0.55pt},
  tgop/.style={draw=cop!55, line width=0.55pt},
  tgc/.style={circle, inner sep=0pt, minimum size=0.35cm, line width=0.5pt, draw=black!80},
  tgb/.style={fill=cbel!#1},
]
\renewcommand{\sfdefault}{LinuxBiolinumT-TLF}
\definecolor{ccl}{RGB}{28, 108, 218}
\colorlet{cli}{green!55!black}
\colorlet{cop}{red!75!black}
\definecolor{cnf}{RGB}{232, 131, 12}
\colorlet{cbel}{teal}
\definecolor{zins}{RGB}{249, 244, 228}
\colorlet{zread}{black!8}
\definecolor{zsol}{RGB}{229, 223, 237}
\input{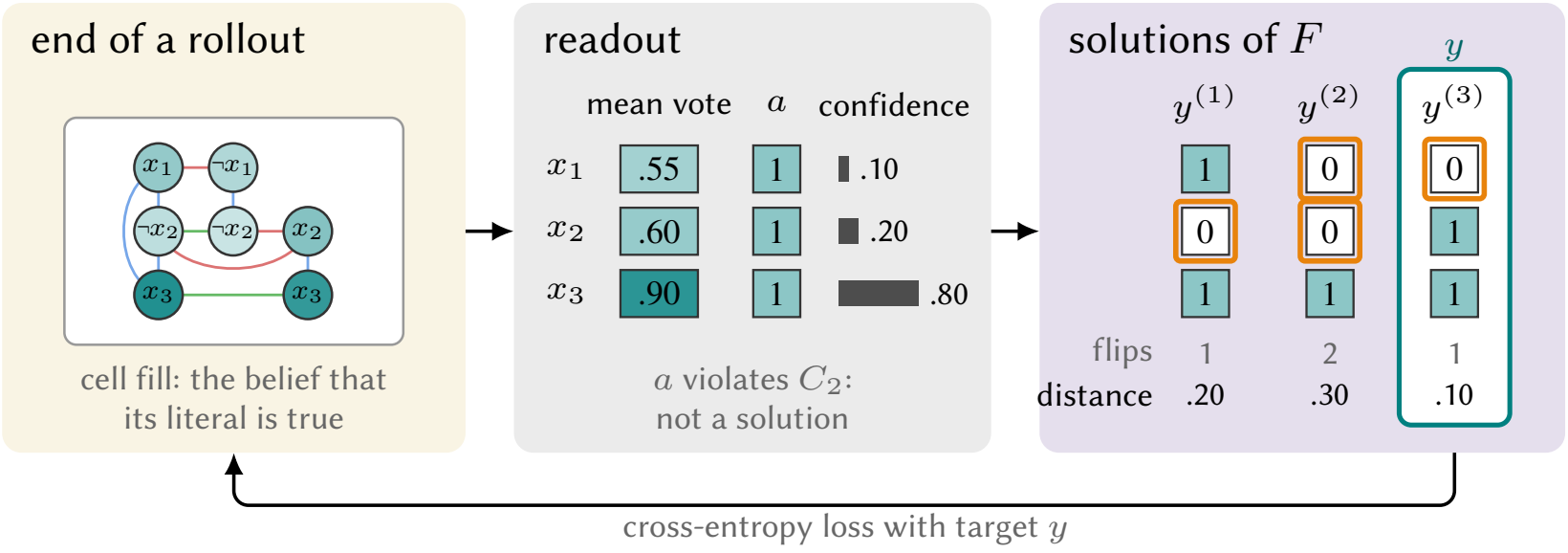}
\def\tgl#1#2#3{\node[inner sep=0pt] at (#1, #2)
  {\setbox0\hbox{\fontsize{7}{8}\selectfont$\def\neg{\mathord{\scalebox{0.7}[1]{$\lnot$}}\mkern-0.7mu}#3$}\ifdim\wd0>11.25pt \resizebox{9pt}{!}{\box0}\else\scalebox{0.8}{\box0}\fi};}
\def\ya{0.55}\def\yb{0.1}\def\yc{-0.35}

\fill[part, zins] (0, -1.5) rectangle (3.35, 1.75);
\fill[part, zread] (3.7, -1.5) rectangle (7.15, 1.75);
\fill[part, zsol] (7.5, -1.5) rectangle (11.3, 1.75);

\node[head, anchor=north west] at (0.15, 1.67) {end of a rollout};
\fill[cardframe] (0.45, -0.72) rectangle (2.9, 0.92);
\begin{scope}[shift={(1.13, 0.56)}, x=0.54cm, y=0.46cm]\tgBeliefs\end{scope}
\node[note] at (1.675, -1.1) {cell fill: the belief that\\its literal is true};
\draw[flow] (3.35, \yb) -- (3.7, \yb);

\node[head, anchor=north west] at (3.85, 1.67) {readout};
\node[lbl] at (4.75, 1.02) {mean vote};
\node[lbl] at (5.6, 1.02) {$a$};
\node[lbl] at (6.45, 1.02) {confidence};
\foreach \v/\y/\p/\c in {x_1/\ya/.55/.10, x_2/\yb/.60/.20, x_3/\yc/.90/.80} {
  \node[lbl] at (4.08, \y) {$\v$};
  \pgfmathtruncatemacro{\pw}{100*pow(\p, 1.7)}
  \node[bit, fill=cbel!\pw, minimum width=0.56cm] at (4.75, \y) {\p};
  \node[bit, fill=cbel!45] at (5.6, \y) {1};
  \fill[black!70] (6.05, {\y-0.09}) rectangle ({6.05+0.72*\c}, {\y+0.09});
  \node[lbl, anchor=west] at ({6.07+0.72*\c}, \y) {\c};
}
\node[note] at (5.425, -1.1) {$a$ violates $C_2$:\\not a solution};
\draw[flow] (7.15, \yb) -- (7.5, \yb);

\node[head, anchor=north west] at (7.65, 1.67) {solutions of $F$};
\fill[cardframe, draw=cbel, line width=1pt] (10.1, -1.3) rectangle (10.9, 1.27);
\foreach \k/\x/\ba/\bb/\bc/\n/\d in {1/8.7/1/0/1/1/.20, 2/9.6/0/0/1/2/.30, 3/10.5/0/1/1/1/.10} {
  \node[lbl] at (\x, 1.02) {$y^{(\k)}$};
  \foreach \b/\y in {\ba/\ya, \bb/\yb, \bc/\yc} {
    \pgfmathsetmacro{\f}{45*\b}
    \pgfmathtruncatemacro{\flip}{1-\b}
    \node[bit, fill=cbel!\f] at (\x, \y) {\b};
    \ifnum\flip=1 \node[draw=cnf, line width=1.1pt, rounded corners=1pt, minimum size=0.43cm, inner sep=0pt] at (\x, \y) {};\fi
  }
  \node[note] at (\x, -0.78) {\n};
  \node[lbl] at (\x, -1.08) {\d};
}
\node[note, anchor=east] at (8.38, -0.78) {flips};
\node[lbl, anchor=east] at (8.38, -1.08) {distance};
\node[lbl, text=cbel!80!black, anchor=south] at (10.5, 1.27) {$y$};

\draw[flow, rounded corners=3pt] (10.5, -1.5) -- (10.5, -1.88) -- (1.675, -1.88) -- (1.675, -1.5);
\node[note, anchor=north] at (6.1, -1.88) {cross-entropy loss with target $y$};
\end{tikzpicture}}
  \caption{\textbf{Closest-target supervision.} Two solutions differ from the readout in a single bit.
  The model is less confident about $x_1$ than about $x_2$, so we choose the solution that flips $x_1$.
  The figure shows confidences before quantization.}
  \label{fig:train-supervised}
\end{figure}

\paragraph{Choosing the target.}
\citet{mojzisek2026neural} minimize the Hamming distance to the predicted assignment.
We weight each disagreement by the model's confidence (\cref{fig:train-supervised}).
Let $a$ be the readout at the end of the student rollout and $\bar p_x$ the mean vote for
variable $x$ (\cref{eq:readout}). For a training formula $F$, we seek a target for \cref{eq:loss} of the form
\begin{equation}
  y \in \argmin_{y'\,\models\, F} \sum_x w_x [\, y'_x \ne a_x \,],
  \qquad c_x = |2\bar p_x-1|,
  \qquad w_x = \max\{1,\mathrm{round}(255\,c_x/\max_z c_z)\}.
  \label{eq:readout-distance}
\end{equation}
If all confidences vanish, we set all weights to one.
We enumerate the solutions of each training formula in advance, up to a cap of 8{,}192.
For 287{,}953 of the 300{,}000 graphs (96.0\%), the list is complete and we minimize
\cref{eq:readout-distance} exactly. For the remaining graphs we use the first solution
returned by CaDiCaL~\citep{cadical} with preferred phases set to $a$.
This fallback need not return a closest solution.

\paragraph{Protocol.}
We train five models from scratch per method on the same 300{,}000 graphs,
each with 4--40 vertices plus one isolated vertex (\cref{sec:setup-problems}).
We use seeds 0--4 and the settings in \cref{tab:training-config}.
Both methods use 64--72 student steps per rollout, without SRS or random reinitialization of cells in stored states.
We evaluate the final EMA weights after 5{,}000 optimizer steps.
The two methods differ in computational cost per update.
Hindsight planting requires teacher rollouts, while supervision requires enumeration or solver calls.

We draw 100 new 3-colorable threshold graphs at each size, disjoint from those used for
model selection in \cref{sec:training-seeds}. Every model receives the same graphs.
For each graph we run five separate rollouts without SRS (seeds 0--4), checking for a solution
every four steps up to 65{,}536 steps. Each rollout counts separately.

\begin{table}[H]
  \centering
  \small
  \begin{tabular}{rlrrrrrrr}
    \toprule
     & & \multicolumn{5}{c}{Training seed} & & \\
    \cmidrule(lr){3-7}
    Vertices & Training method & 0 & 1 & 2 & 3 & 4 & Mean & Std.\ dev. \\
    \midrule
    300 & Hindsight planting & 93.0 & 90.0 & 90.0 & 95.0 & 94.4 & 92.5 & 2.4 \\
    \rowstripe & Closest-target supervision & 94.4 & 95.4 & 94.4 & 88.0 & 95.0 & 93.4 & 3.1 \\
    \midrule
    400 & Hindsight planting & 84.0 & 82.6 & 82.6 & 83.2 & 82.6 & 83.0 & 0.6 \\
    \rowstripe & Closest-target supervision & 74.8 & 84.8 & 75.8 & 62.6 & 75.2 & 74.6 & 7.9 \\
    \bottomrule
  \end{tabular}
  \caption{\textbf{3-coloring with and without solution labels.} Each seed column gives the percentage
  of 500 rollouts that found a valid coloring. We report the mean and sample standard deviation
  (in percentage points) across the five training seeds.}
  \label{tab:color-supervision}
\end{table}

\subsection{Solve Rate over Time}
\begin{figure}[!htb]
  \centering
  \includegraphics[width=0.325\linewidth]{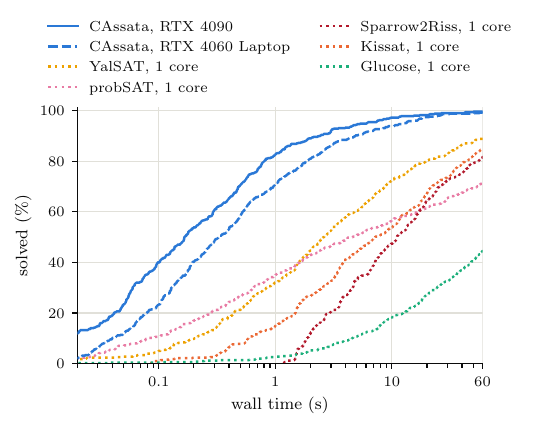}\hfill
  \includegraphics[width=0.325\linewidth]{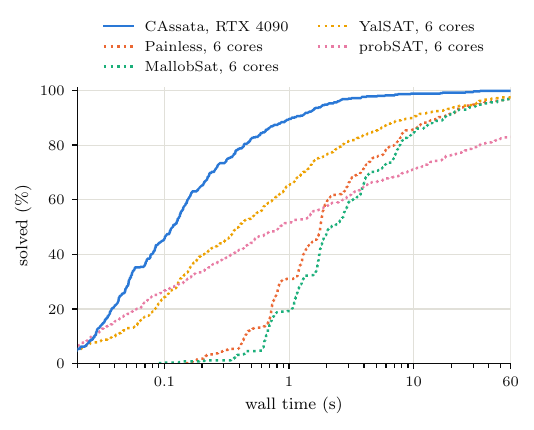}\hfill
  \includegraphics[width=0.325\linewidth]{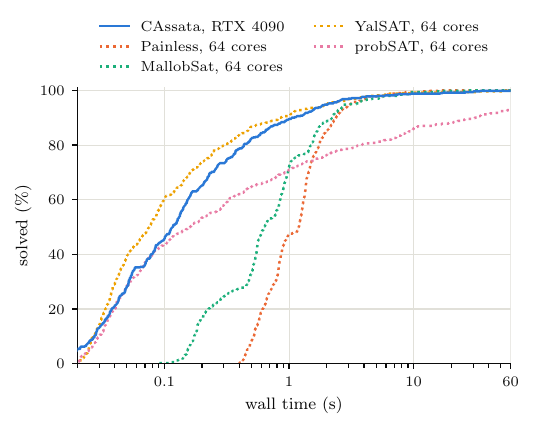}
  \caption{\textbf{Solve rate over time} on $k$-SAT with 1{,}000 variables, one-minute limit per instance. Left: CAssata with 1 rollout on the workstation and on a laptop GPU, solvers on 1 core of the workstation. Middle: workstation, CAssata with 6 parallel rollouts and solvers on 6 cores. Right: solvers on 64 cores of the server CPU, with the same 6 CAssata rollouts on the workstation GPU as reference.}
  \label{fig:sr1000-solvers}
\end{figure}

\Cref{fig:sr1000-solvers} shows the solve rates of \cref{tab:sr1000-solvers} over time.
Some curves start above zero, as the time axis begins at 20\,ms.
The short plateau at 58\,ms in the curve of CAssata with 6 rollouts comes from the first reduction, for which the graph is rebuilt.
On 6 cores, the steps in the curves of Painless and MallobSat are 0.5\,s apart, which matches the interval at which their threads exchange learned clauses.
Sparrow2Riss starts late, at 1.2\,s, because it first preprocesses the formula.

\subsection{Solve Times on 3-Coloring and Sudoku}
\label{sec:appendix-other-timings}
\Cref{tab:other-timings} gives solve times on 3-coloring and Sudoku, from a small sample with one run per instance and a limit of 10 seconds.
All solvers run on the workstation of \cref{sec:setup-hardware}, CAssata on its NVIDIA RTX 4090 and the classical solvers on its AMD Ryzen 5 5600G (6 cores).

On 3-coloring with 400 vertices, Kissat and Glucose solve more instances than one rollout of CAssata,
and Painless and MallobSat solve more than 6 rollouts.
With 600 vertices, 6 rollouts of CAssata have the lowest median among the solvers using all cores,
but Painless and MallobSat solve more instances within the limit.
With 32 rollouts on the same GPU (not in the table), CAssata is slightly ahead in 10-second solving limit,
with 83\% solved at a median of 1.4\,s.

YalSAT solves fewer 3-coloring instances than CAssata and is similarly fast on Sudoku, where Kissat and Glucose are much faster.
The Sudoku instances are small (Glucose solves them in 4\,ms at the median), so we attribute most of the time
of Painless and MallobSat there to their preprocessing of the formula.
\begin{table}[!htb]
  \centering
  \small
  \begin{tabular}{llrrrr}
    \toprule
    Instances & Solver & Solved (\%) & P5 (s) & P50 (s) & P95 (s) \\
    \midrule
    \rowours 3-coloring, 400 vertices & CAssata, RTX 4090, 1 rollout & 90.0{\scriptsize\,$\pm$\,3.0} & 0.030 & 0.531 & ${>}10$ \\
    \rowstripe \quad (100 graphs) & YalSAT, 1 core & 70.0{\scriptsize\,$\pm$\,4.6} & 0.160 & 4.096 & ${>}10$ \\
     & Kissat, 1 core & \textbf{100.0} & 0.041 & 0.380 & \textbf{1.248} \\
    \rowstripe  & Glucose, 1 core & \textbf{100.0} & \textbf{0.021} & \textbf{0.257} & 2.689 \\
    \addlinespace
    \rowours  & CAssata, RTX 4090, 6 rollouts & 98.0{\scriptsize\,$\pm$\,1.4} & \textbf{0.020} & 0.178 & 5.113 \\
    \rowstripe  & YalSAT, 6 cores & 93.0{\scriptsize\,$\pm$\,2.6} & 0.057 & 0.533 & ${>}10$ \\
     & MallobSat, 6 cores & \textbf{100.0} & 0.060 & 0.211 & 0.968 \\
    \rowstripe  & Painless, 6 cores & \textbf{100.0} & 0.127 & \textbf{0.156} & \textbf{0.377} \\
    \midrule
    \rowours 3-coloring, 600 vertices & CAssata, RTX 4090, 1 rollout & \textbf{60.0}{\scriptsize\,$\pm$\,4.9} & \textbf{0.237} & \textbf{5.478} & ${>}10$ \\
    \rowstripe \quad (100 graphs) & YalSAT, 1 core & 23.0{\scriptsize\,$\pm$\,4.2} & 1.290 & ${>}10$ & ${>}10$ \\
     & Kissat, 1 core & 44.0{\scriptsize\,$\pm$\,5.0} & 0.460 & ${>}10$ & ${>}10$ \\
    \rowstripe  & Glucose, 1 core & 38.0{\scriptsize\,$\pm$\,4.9} & 0.933 & ${>}10$ & ${>}10$ \\
    \addlinespace
    \rowours  & CAssata, RTX 4090, 6 rollouts & 73.0{\scriptsize\,$\pm$\,4.4} & \textbf{0.054} & \textbf{1.562} & ${>}10$ \\
    \rowstripe  & YalSAT, 6 cores & 58.0{\scriptsize\,$\pm$\,4.9} & 0.270 & 4.908 & ${>}10$ \\
     & MallobSat, 6 cores & 78.0{\scriptsize\,$\pm$\,4.1} & 0.261 & 3.044 & ${>}10$ \\
    \rowstripe  & Painless, 6 cores & \textbf{81.0}{\scriptsize\,$\pm$\,3.9} & 0.356 & 1.961 & ${>}10$ \\
    \midrule
    \rowours Sudoku-Extreme & CAssata, RTX 4090, 1 rollout & \textbf{100.0} & 0.005 & 0.074 & 0.687 \\
    \rowstripe \quad (500 puzzles) & YalSAT, 1 core & \textbf{100.0} & 0.005 & 0.100 & 0.812 \\
     & Kissat, 1 core & \textbf{100.0} & \textbf{0.002} & 0.013 & 0.016 \\
    \rowstripe  & Glucose, 1 core & \textbf{100.0} & 0.003 & \textbf{0.004} & \textbf{0.005} \\
    \addlinespace
    \rowours  & CAssata, RTX 4090, 6 rollouts & \textbf{100.0} & 0.005 & \textbf{0.022} & 0.125 \\
    \rowstripe  & YalSAT, 6 cores & \textbf{100.0} & \textbf{0.003} & 0.023 & 0.137 \\
     & MallobSat, 6 cores & \textbf{100.0} & 0.027 & 0.043 & \textbf{0.043} \\
    \rowstripe  & Painless, 6 cores & \textbf{100.0} & 0.122 & 0.124 & 0.134 \\
    \bottomrule
  \end{tabular}
  \caption{\textbf{Solve times} on 3-coloring and Sudoku, 10-second limit per instance, columns as in \cref{tab:sr1000-solvers}.
  3-coloring: random graphs at the colorability threshold (\cref{sec:setup-problems}), with a plain rollout.
  Sudoku: test puzzles drawn evenly over the difficulty ratings, after unit propagation, with an SRS rollout on one branch at a time and 162 steps per stage.}
  \label{tab:other-timings}
\end{table}

\subsection{Solve Rate over Rollout Steps}
\label{sec:appendix-rollout-steps}
\begin{figure}[!htb]
  \centering
  \includegraphics[width=0.49\linewidth]{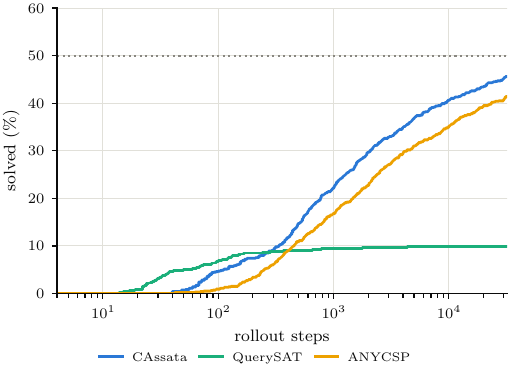}\hfill
  \includegraphics[width=0.49\linewidth]{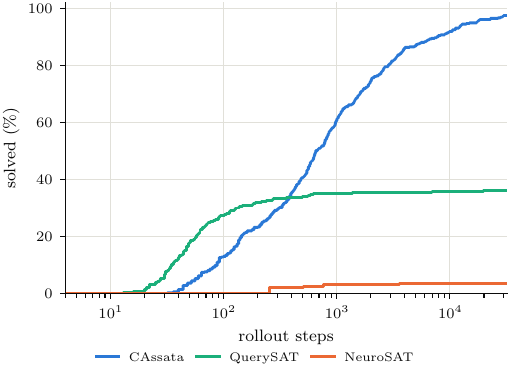}
  \caption{\textbf{Solve rate over rollout steps} with 500 variables, one rollout per instance, up to the budget of $64n = 32{,}000$ steps of \cref{fig:scaling}.
  Left: the 1{,}000 random 3-SAT instances, with the 50\% reference shown dotted, for CAssata, QuerySAT and ANYCSP.
  Right: the 500 satisfiable $k$-SAT instances, for CAssata, QuerySAT and NeuroSAT.
  CAssata is training seed 0 with its SRS rollout.}
  \label{fig:rollout-progress}
\end{figure}

\Cref{fig:rollout-progress} shows the solve rate over the steps of one rollout on the 500-variable instances of \cref{fig:scaling}.
On 3-SAT, CAssata and ANYCSP keep solving until the end of the budget,
while QuerySAT finds almost all of its solutions within the first $2n$ steps.
On $k$-SAT, QuerySAT goes from 35\% within $2n$ steps to 36\% within $64n$ steps, and CAssata from 61\% to 98\%.

\subsection{Inference Speed}
\begin{table}[H]
  \centering
  \begin{tabular}{lrrr}
    \toprule
     & & \multicolumn{2}{c}{Steps in one minute} \\
    \cmidrule(lr){3-4}
    Setup & Time per step ($\mu$s) & per rollout & all rollouts \\
    \midrule
    RTX 4060 Laptop, 1 rollout & 116 & 517{,}000 & 517{,}000 \\
    \rowstripe RTX 4090, 1 rollout & 56 & 1{,}080{,}000 & 1{,}080{,}000 \\
    RTX 4090, 6 parallel rollouts & 148 & 404{,}000 & 2{,}420{,}000 \\
    \rowstripe RTX 4090, 12 parallel rollouts & 242 & 248{,}000 & 2{,}980{,}000 \\
    \bottomrule
  \end{tabular}
  \caption{\textbf{Inference speed} on $k$-SAT with 1{,}000 variables, in the SRS rollout with a stage length of 384 steps. A step advances all parallel rollouts of an instance. Times include graph rebuilds and the solve check every 4 steps.}
  \label{tab:nca-step-time}
\end{table}

\subsection{Solve Rate by Steps (Sudoku-Extreme and 3-Coloring)}
\begin{figure}[!htb]
  \centering
  \includegraphics[width=\linewidth]{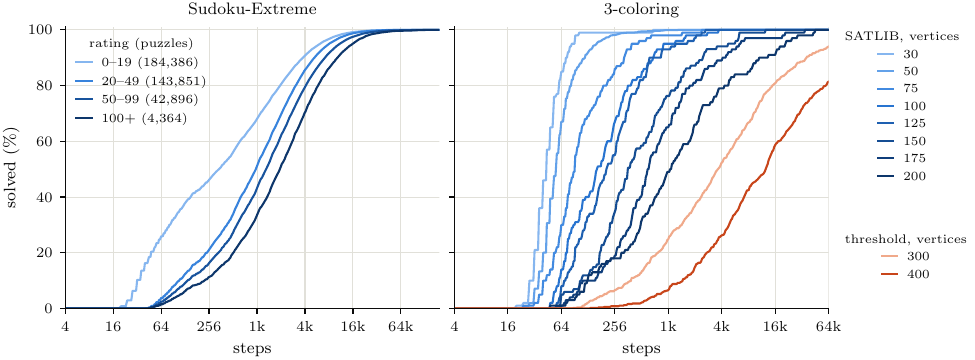}
  \caption{\textbf{Solve rate on Sudoku-Extreme and 3-coloring} over the steps of one rollout.
  Left: the 375{,}497 test puzzles that unit propagation does not solve, by rating.
  Right: the instances and runs of \cref{tab:3color}, by number of vertices, up to the budget of 65{,}536 steps.}
  \label{fig:sudoku-solve-rate}
\end{figure}

On Sudoku-Extreme, the median number of steps rises from 338 for ratings 0--19 to 1{,}984 for ratings of 100 and more (\cref{fig:sudoku-solve-rate}).
On 3-coloring, it rises from 44 at 30 vertices to 12{,}836 at 400 (\cref{tab:3color}).

\section{Dynamics and Interventions}
\label{sec:dynamics}

\subsection{Search Dynamics}
\label{sec:search-dynamics}

\begin{figure}[!tbp]
  \centering
  \includegraphics[width=\linewidth]{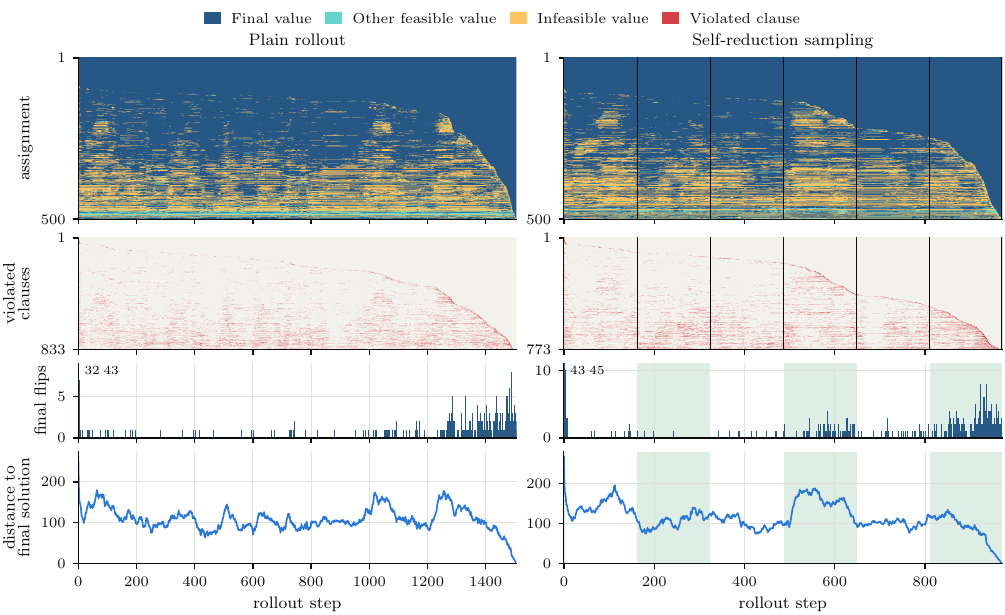}
  \caption{\textbf{Search dynamics on $k$-SAT with $n = 500$.}
    One solved run of the plain rollout and one with SRS on the same formula.
    A column is an update step.
    Top: each row is a variable, ordered by the step of its final flip.
    Blue matches the final solution. Other values occur in another solution (teal) or in none (yellow).
    Second: each row is a clause violated at least once after the first update, ordered by the step from which it stays satisfied.
    Red marks a violation.
    Third: number of variables whose final flip falls on each step. The bars of steps 0 and 1 are cut, with their counts printed.
    Bottom: number of variables that differ from the final solution.
    With SRS, black lines separate the stages. Shaded steps run on a formula with one variable fixed,
    which is satisfiable (green) or not (red).}
  \label{fig:dynamics-ksat}
\end{figure}

\begin{figure}[!tbp]
  \centering
  \includegraphics[width=\linewidth]{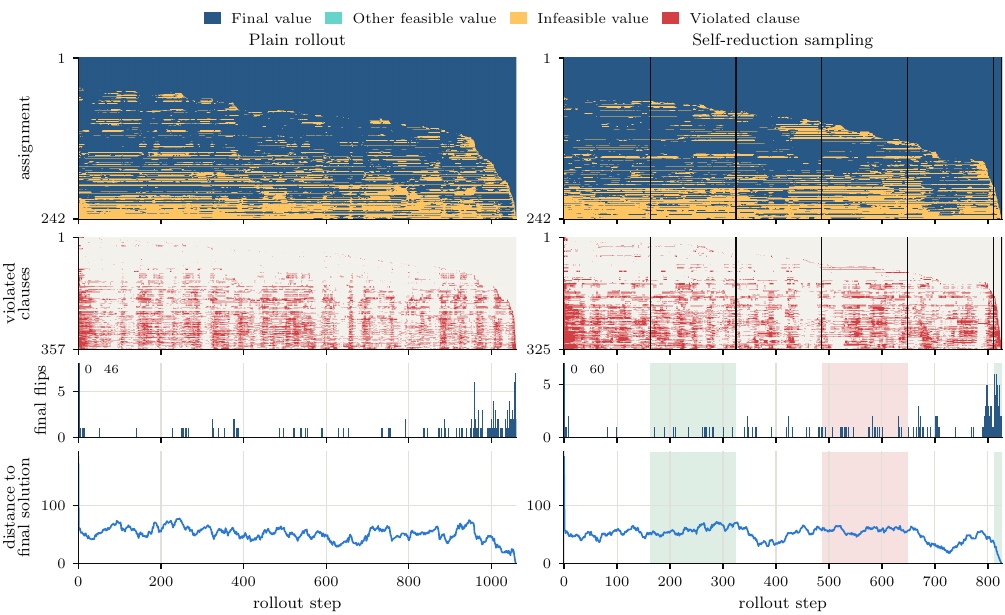}
  \caption{\textbf{Search dynamics on Sudoku.}
    One solved run of the plain rollout and one with SRS on the same puzzle of rating 20,
    drawn as in \cref{fig:dynamics-ksat}.}
  \label{fig:dynamics-sudoku}
\end{figure}

\Cref{fig:dynamics-ksat,fig:dynamics-sudoku} show the search dynamics of the NCA
with the plain rollout and with SRS on the same instance.
We show a 500-variable formula and a rating-20 puzzle as illustrations.
The plots follow only the branch whose state we retain or that solves the instance.
The horizontal axis omits work on its sibling, so the lengths cannot be compared as step budgets.
For the paired comparison charging both branches, see \cref{tab:srs}.

In these two plain rollouts, 15.0\% of variables on $k$-SAT and 19.0\% on Sudoku
keep their final values from the first update onward.
On the Sudoku example the first update sets every variable to false.
Only 58 of the 242 variables are true in the final assignment, so this update alone
matches most bits without placing a single digit.
On the $k$-SAT example the number of violated clauses falls from 152 after the first update
to 8 within 31 steps and later rises to 57 before the search succeeds.
Neither bit agreement nor the violation count measures progress monotonically.

\subsection{Interventions}
\label{sec:interventions}

\begin{figure}[!tbp]
  \centering
  \includegraphics[width=\linewidth]{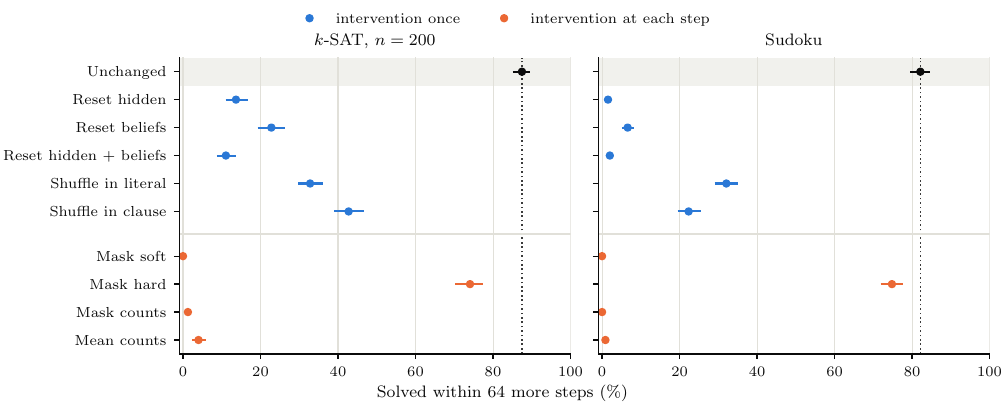}
  \caption{\textbf{Continuing the search after state and feature ablations.}
    Average solve rate over the continuations.
    Bars show 95\% percentile intervals from 2{,}000 bootstrap samples of instances, keeping all runs and continuations together.
    Resets redraw the named channels from an initial state. Shuffles permute the hidden channels among the cells of the same literal or clause.
    Both are applied once and keep every cell on the sphere.
    Masking removes the features at every step, and \emph{mean counts} replaces the counts by their mean over the instance.}
  \label{fig:dynamics-interventions}
\end{figure}

For each task we select 500 plain runs that first solve after step 64 and by step 4{,}096.
We return to the state 32 steps before that solution and sample three 64-step continuations
per intervention, pairing the update masks across conditions.
The sample covers 317 distinct $k$-SAT formulas with 200 variables and 500 of the highest-rated Sudoku-Extreme test puzzles.
Even without intervention, only 1{,}312 of 1{,}500 continuations solve on $k$-SAT
and 1{,}232 on Sudoku (\cref{fig:dynamics-interventions}).

Masking the hard clause features at every step lowers these counts to 1{,}111 and 1{,}122.
Masking soft features yields zero solves on both tasks, and masking counts yields 19 and zero.
Resetting hidden channels once while retaining beliefs yields 205 and 23 solves.
These measurements concern dependence on features and state near a known solution.
They do not show how a model retrained without those features would perform.

\clearpage

\section{Notation}
\label{sec:notation}
\cref{tab:notation} lists the symbols we use throughout the paper, and \cref{tab:terms} explains the terms.
\begin{table}[H]
  \centering
  \begin{tabular}{ll}
    \toprule
    Symbol & Meaning \\
    \midrule
    $F$, $F'$ & original CNF formula and its modification satisfied by the target assignment \\
    \rowstripe $n$, $k$ & number of variables and maximum clause width \\
    $x$, $O(x)$ & variable and set of its occurrences in either polarity \\
    \rowstripe $x(i)$, $\nu_i$ & variable of cell $i$ and indicator that its literal is negated \\
    $I$, $\mathcal R(I,y)$ & instance and assertion that $y$ is a witness to $I$ \\
    \rowstripe $\rho$, $S$, $s$ & partial assignment, its domain and the domain size $s=|S|$ \\
    $I|_\rho$, $F|_{x=v}$ & restriction by $\rho$ and the special case of fixing $x$ to $v$ in $F$ \\
    \rowstripe $N$, $N_{\mathrm{test}}$ & number of cells and number of test instances, respectively \\
    $h$, $h_i$, $h_{i,0}$ & full state, state of cell $i$ and its belief logit \\
    \rowstripe $\tilde h_i$, $C$, $D$ & cell state with features, $C=16$ state channels and $D=C+7$ entries in total \\
    $R$, $\tau$ & cell state radius ($5$) and target logit magnitude ($4.5$) \\
    \rowstripe $\mathcal N_r(i)$ & neighbors of cell $i$ along edges of type $r$ \\
    $\alpha_{ij}^{r,u}$, $z_i^{r,u}$, $d$ & attention weight on sender $j$, message and message width for head $u$ of type $r$ \\
    \rowstripe $\bar p_x$, $a$ & mean vote for variable $x$ and rounded assignment (\cref{eq:readout}) \\
    $y$ & target assignment for the loss (\cref{eq:loss}) \\
    \rowstripe $\theta$, $\overline{\theta}$ & student weights and their exponential moving average used by the teacher \\
    $T$, $\kappa$ & student steps per stage and teacher multiplier ($\kappa T$ teacher steps) \\
    \rowstripe $\mathcal V$ & vertex set of a sampled graph, before adding an isolated vertex in training \\
    $M$, $b$ & semiprime $M=pq$ and number of bits in each prime factor \\
    \bottomrule
  \end{tabular}
  \caption{\textbf{Symbols.}}
  \label{tab:notation}
\end{table}

\begin{table}[H]
  \centering
  \small
  \begin{tabular}{ll}
    \toprule
    Term & Meaning \\
    \midrule
    Belief & A cell's current estimate that its literal is true, $\sigma(h_{i,0})$. \\
    \rowstripe Branch & A stage on a reduced instance. The two values of $x$ give two branches. \\
    Cell & The unit of the automaton. One cell represents one literal occurrence of the CNF. \\
    \rowstripe Initial state & Zero belief logit and random hidden channels with norm $R$. \\
    Occurrence & One appearance of a literal in a clause. \\
    \rowstripe Planting & Creating an instance $F'$, given an assignment $y$, such that $y$ satisfies $F'$. \\
    Pool & The training instances with their last states. Training steps draw from it and write back. \\
    \rowstripe Readout & Calculating the assignment $a$ from the belief channels of all cells. \\
    Reduction & Fixing a variable $x$ to a value $v$, which gives the smaller formula $F|_{x=v}$. \\
    \rowstripe Rollout & A sequence of update steps starting from a given state. \\
    Self-reduction sampling (SRS) & Fixing sampled variables to derive targets or to lift solutions. \\
    \rowstripe SRS rollout & A rollout alternating between full and restricted formulas. \\
    Stage & An SRS segment of a rollout on a fixed formula, either a parent, a branch or an undo. \\
    \rowstripe Stage length & Update steps per stage. In training, $T$ for the student and $\kappa T$ for the teacher. \\
    Undo & Returning to the full formula and reinitializing the cells the restriction removed. \\
    \bottomrule
  \end{tabular}
  \caption{\textbf{Terms.}}
  \label{tab:terms}
\end{table}

\end{document}